\documentclass[lettersize,journal]{IEEEtran}
\usepackage{amsmath,amsfonts,amssymb}
\usepackage{amsthm}
\usepackage{algorithmic}
\usepackage{algorithm}
\usepackage{array}
\usepackage[caption=false,font=normalsize,labelfont=sf,textfont=sf]{subfig}
\usepackage{textcomp}
\usepackage{stfloats}
\usepackage{url}
\usepackage{graphicx}
\usepackage{cite}
\usepackage{booktabs}
\usepackage{multirow}
\usepackage{paralist}
\usepackage{comment}
\usepackage[colorlinks=true,linkcolor=blue,citecolor=blue,urlcolor=blue,bookmarksnumbered=true]{hyperref}
\let\Tilde\tilde

\newsavebox\CBox
\def\textBF#1{\sbox\CBox{#1}\resizebox{\wd\CBox}{\ht\CBox}{\textbf{#1}}}
\newcommand{\ms}[2]{#1\,${\scriptstyle \pm\,\text{#2}}$}

\newtheorem{theorem}{Theorem}
\newtheorem{lemma}{Lemma}

\newtheorem{proposition}{Proposition}
\newtheorem{assumption}{Assumption}
\newtheorem{remark}{Remark}

\begin{document}

\title{Towards Robust Continual Learning with Semantic-Gradient Coherence}

\author{Zijie~Zhou,
        Wanxing~Zhu,
        Wangshu~Ma,
        Qihe~Liu,
        Shijie~Zhou,
        Jiguo~Yu,~\IEEEmembership{Fellow,~IEEE},
        and~Fei~Ye*%
\thanks{
Zijie Zhou, Wanxing Zhu, Wangshu Ma, Qihe Liu, Shijie Zhou, Jiguo Yu and Fei Ye
are with the University of Electronic Science and Technology
of China, Chengdu 610054, China
(e-mail: 2022091601013@std.uestc.edu.cn;
202611090923@std.uestc.edu.cn;
2024090903026@std.uestc.edu.cn;
qiheliu@uestc.edu.cn;
sjzhou@uestc.edu.cn;
jiguoyu17@uestc.edu.cn;
feiye@uestc.edu.cn).%
}
\thanks{* Corresponding author.}%
}


\maketitle

\begin{abstract}
Continual learning methods typically assume clean training streams, an assumption that breaks down in open-world deployments where adversaries can inject poisoned samples into sequentially arriving tasks and such a setting is called Continual Learning under Data Poisoning (CLDP). This forces the model to simultaneously resist malicious supervision signals and mitigate catastrophic forgetting. Although the recent parameter-efficient adaptation methods based on Low-Rank Adaptation (LoRA) have achieved excellent performance in continual learning, they fail to deal with CLDP due to the lack of the robust mechanism. Therefore, we propose a LoRA-based dynamically expandable framework that tackles malicious supervision signals and mitigates forgetting within a CLDP paradigm. At its core, Dual-View Poison Sample Credibility Estimation (DVPSCE) performs prototype discovery on the hyperspherical feature manifold induced by a frozen pretrained vision transformer, combining label-consistency and semantic nearest-prototype confidence to produce reliable credibility estimates even when observed labels are corrupted. Building on these estimates, we introduce a Gradient-Coherent Sample Recovery and Optimization (GCSRO) that measures the alignment between sample-induced gradients and class-prototype gradients to recover informative supervision signals from suspicious samples, which are then incorporated via adaptive reliability weighting. The empirical results demonstrate that our approach achieves the state-of-the-art performance with substantially smaller degradation.
\end{abstract}

\begin{IEEEkeywords}
Continual learning, data poisoning, parameter-efficient fine-tuning, low-rank adaptation, sample credibility estimation, gradient coherence.
\end{IEEEkeywords}

\section{Introduction}
\IEEEPARstart{C}{ontinual} learning (CL) seeks to enable a model to acquire knowledge from a sequence of tasks without catastrophically forgetting previously learned concepts \cite{LifeLong_review}. This capability is essential for open-world systems, such as autonomous driving, medical image analysis, and continuously deployed recognition services, where data distributions and task requirements evolve over time. Most existing CL methods, however, are developed under a restrictive assumption in which the incoming training stream is clean and correctly annotated. In realistic deployments, this assumption is difficult to maintain because training data may originate from weakly curated sources, unreliable annotators, compromised collection pipelines, or malicious users \cite{AutonomousSurvey}.

\begin{figure}[t]
    \centering
    \includegraphics[width=0.49\linewidth]{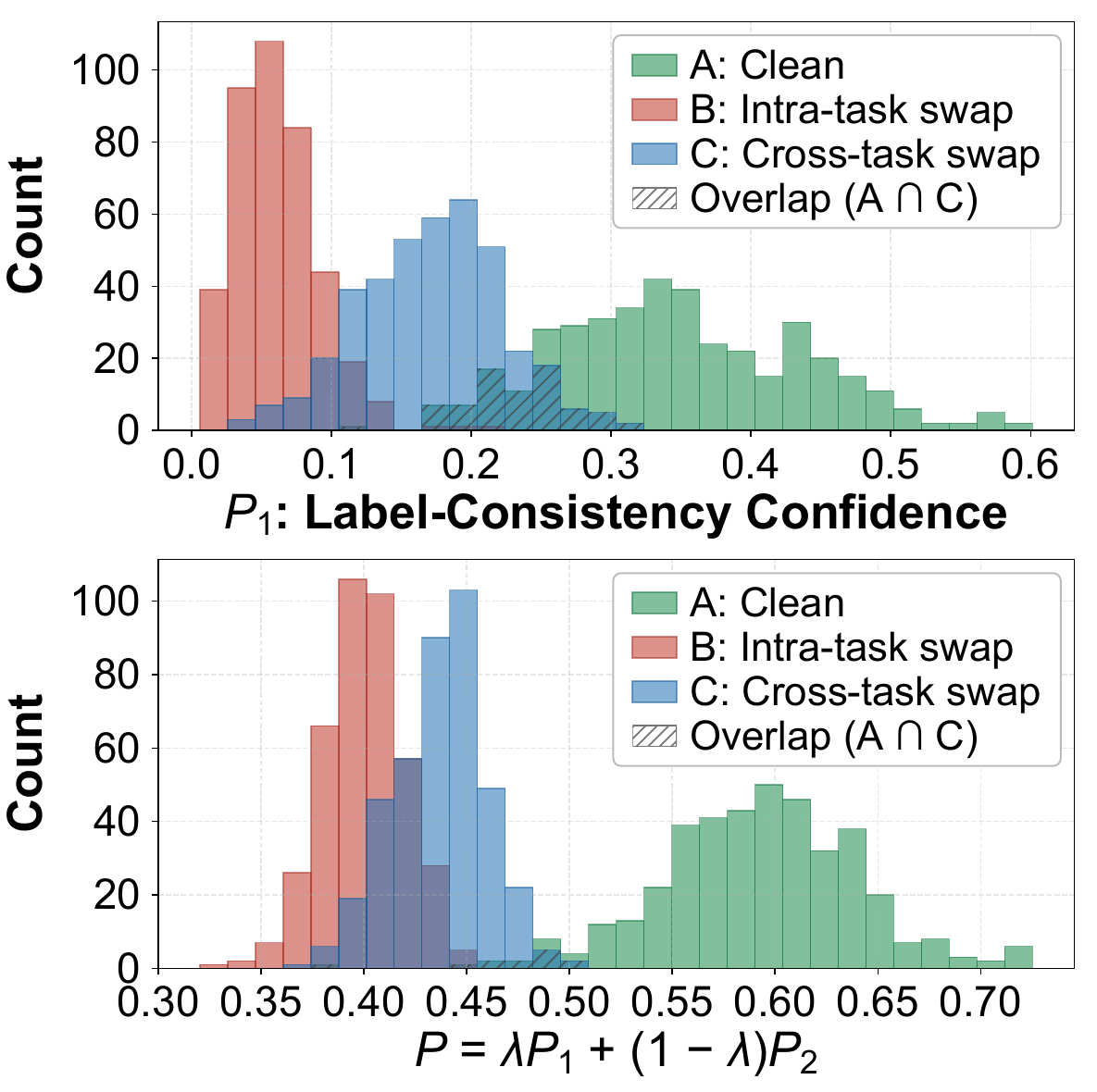}
    \hfill
    \includegraphics[width=0.49\linewidth]{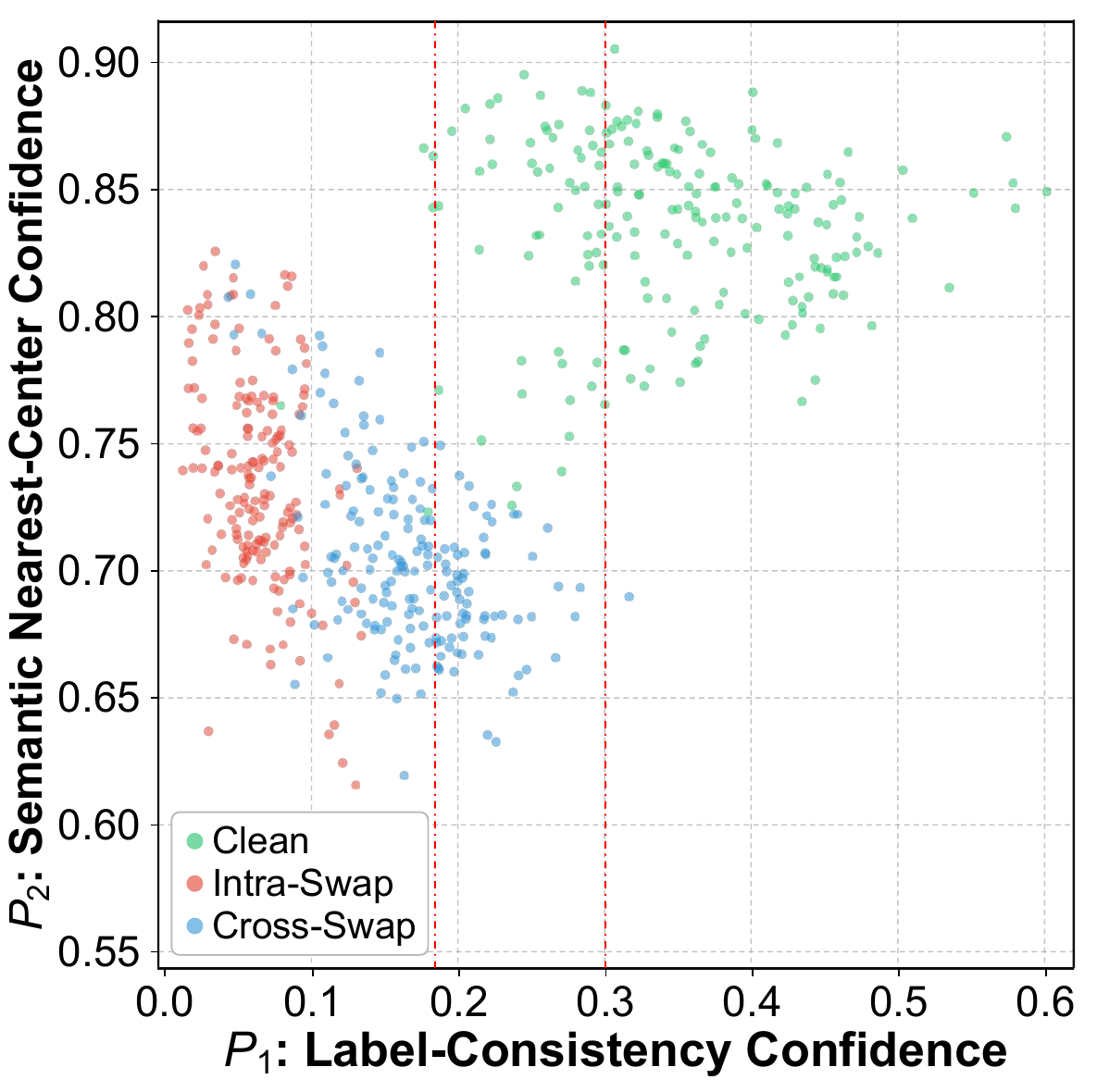}
    \caption{(Left) Histogram comparison of credibility scores for clean and poisoned samples under single-view $P_1$ (label-consistency confidence) and our dual-view joint criterion $P$.
    (Right) Scatter plot showing the correlation between single-view $P_1$ and $P_2$ scores for all training samples. 
    }
    \label{fig:intro}
\end{figure}

When poisoned samples enter a continual learning stream, their influence is more persistent than in conventional offline learning \cite{Brainwash}. In a static setting, corrupted supervision mainly affects the decision boundary learned from a fixed dataset \cite{dataPoisoning}. In continual learning, the resulting errors can be encoded into task-specific parameters, distort subsequent representation adaptation, and propagate across future tasks. Therefore, the model must address two coupled risks simultaneously, including catastrophic forgetting caused by sequential adaptation \cite{LifeLong_review} and error accumulation caused by poisoned supervision \cite{AttackPrompt}. We refer to this setting as Continual Learning under Data Poisoning (CLDP).

CLDP cannot be adequately addressed by directly combining an existing continual learning method with a conventional robust-learning defense. Standard CL approaches, including replay \cite{MemoryReplayGAN}, regularization \cite{EWC}, and parameter isolation \cite{LifelongDynamicTS}, are primarily designed to reduce network forgetting rather than to determine whether an incoming sample is trustworthy. Conversely, robust learning methods for static datasets commonly rely on stable representations, global training statistics, loss memorization patterns, or repeated access to the entire dataset \cite{NoisyLabel}. These assumptions break down in continual learning, where task distributions change over time, historical data may be unavailable, and the classifier is particularly unstable during the early optimization stage of each task \cite{LifelongDynamicTS}. As a result, confidence-based filtering can mistakenly accept poisoned samples or reject informative hard samples, while prototypes estimated from adapted and contaminated representations may themselves drift away from the underlying semantic structure.

Parameter-efficient continual learning further exposes this vulnerability under CLDP \cite{Inflora}. Low-Rank Adaptation (LoRA) freezes pretrained weights and learns lightweight low-rank updates~\cite{hu2022lora}, which continual learners use for efficient task adaptation~\cite{KeepLoRA}. Although this parameter isolation limits direct interference between tasks, it does not prevent corrupted samples from contaminating the newly created adapter \cite{Inflora}. Once a poisoned supervision signal is encoded in a task expert, the corresponding error may persist throughout later inference.

Based on limitations of the existing studies, this work aims to address CLDP from two observations. First, although task-specific adapters and classifiers evolve during CL, the representation space of a frozen large-scale pretrained vision transformer retains relatively stable compared with task-adapted representations. After L2 normalization, its features lie on a hyperspherical manifold, where angular relationships provide a more stable measure of semantic compatibility than classifier confidence or feature magnitude. Second, a suspicious sample should not be judged solely by its observed label or prediction confidence. Its usefulness can also be assessed from the optimization direction it induces. If assigning the sample to a candidate class produces a gradient aligned with the canonical gradient of trusted samples from that class, the sample may still provide recoverable supervision.

Based on these observations, we propose a dynamically expandable LoRA framework for CLDP that couples semantic credibility estimation with gradient-coherent sample recovery. Specifically, within the stable feature space of the pre-trained backbone, we introduce Dual-View Poison Sample Credibility Estimation (DVPSCE) that discovers class prototypes through spherical clustering and maintains them using purity-controlled exponential moving-average updates. Based on class prototypes, we aim to estimate the sample reliability by initially investigating the Label-Consistency Confidence ($P_1$) that measures
agreement with the observed annotation and the results are presented in Fig.~\ref{fig:intro}, which shows that $P_1$ is insufficient for identifying
cross-class poisoned samples. To alleviate this limitation, DVPSCE also introduces another criterion called Nearest Prototype Semantic Confidence ($P_2$) that evaluates whether the
sample matches any discovered class structure independently
of its assigned label. As shown in Fig.~\ref{fig:intro}, although some cross-class poisoned samples overlap with clean samples in the $P_1$ space, $P_2$ provides additional semantic discrimination and has a better capability to detect poisoned samples. Therefore, DVPSCE implements the sample credibility estimation by designing a dual-criteria consisting of $P_1$ and $P_2$, aiming to capture complementary reliability cues from label consistency and semantic compatibility perspectives, respectively.

Built on the sample reliability estimation from DVPSCE, our framework further introduces Gradient-Coherent Sample Recovery and Optimization (GCSRO) to recover informative supervision from the untrusted subset. For each suspicious sample, GCSRO compares the sample-induced gradient under each candidate label with a class-specific prototype gradient estimated from trusted samples. The maximum gradient alignment indicates whether the sample can generate an update direction compatible with a known semantic class. Samples that satisfy this gradient-coherence criterion are assigned prototype-based pseudo-labels and reintroduced into training with adaptive reliability weights, whereas samples inconsistent with all class gradients remain suppressed.

A further distinction of GCSRO is its decoupled optimization strategy. Trusted samples and recovered samples are optimized through separate backward and parameter-update steps instead of being merged into a single loss. This separation preserves the trusted gradient state used to evaluate suspicious samples and prevents uncertain pseudo-labeled gradients from contaminating the reference signal during reliability estimation. Consequently, the proposed framework establishes a progressive process of semantic screening, gradient verification, supervision recovery, and reliability-aware adaptation within a unified optimization framework.


The empirical results demonstrate that the proposed approach achieves the state-of-the-art performance. The main contributions of this work are summarized as follows:
\begin{compactitem}
\item We formulate the problem of continual learning under data poisoning and highlight the unique challenges caused by the interaction between representation drift, catastrophic forgetting, and poisoned supervision signals.
    \item We propose a DVPSCE mechanism that discovers robust semantic prototypes on the hyperspherical manifold and estimates sample reliability from complementary semantic perspectives.
    \item We introduce a GCSRO strategy that recovers informative supervision signals from suspicious samples through gradient alignment and adaptive reliability weighting.
    \item We construct a series of benchmarks and the empirical results demonstrate that our approach achieves the state-of-the-art performance with substantially smaller degradation.
\end{compactitem}

\section{Related Work}

\noindent
\textbf{Continual Learning.} Regularization, experience replay, and architectural expansion are common strategies for mitigating catastrophic forgetting~\cite{LifeLong_review,EWC,MeasureForgetting,ExperienceReplay,Yan2021DER,ReusableCL}.
Gradient-based sample selection diversifies the gradients represented in an online replay buffer~\cite{aljundi2019gradient}. DEMD expands memory distributions without task boundaries by comparing incoming samples with stored distributions~\cite{Ye_2025_CVPR}. DSEF uses static and dynamic feature branches and adds lightweight task experts to improve robustness in online continual learning~\cite{yedynamic}.
Prototype-based approaches update class representations as the stream evolves~\cite{ContinualPrototype}. PASS++ uses self-supervision to reduce representation bias and augments old-class prototypes to help preserve decision boundaries without storing old examples~\cite{Zhu_2025}.
Pretrained models have made lightweight adaptation practical for continual learning~\cite{Closer_ContinualLearning,PromptingCL,KeepLoRA}. InfLoRA constrains low-rank updates to reduce interference~\cite{Inflora}, while MoE-Adapters++ dynamically selects expert adapters for vision-language models~\cite{DBLP:journals/pami/YuHZZHWLH25}.

\noindent
\textbf{Robust Learning.} DivideMix models per-sample losses and treats suspected noisy examples as unlabeled during semi-supervised training~\cite{li2020dividemix}. Lan et al. use earlier model states as teachers in class-wise self-distillation to correct errors from noisy labels during training~\cite{73f369875da44a9d84e9131b0dd60b59}.
Robustness has also been studied against adversarial perturbations in continual learning~\cite{DefenseWithoutForgetting} and against training-data poisoning in federated learning and classifier-guided diffusion~\cite{algethami2026entropy,yang2026provably}.
In a sequential stream, the current classifier is still adapting when new labels must be assessed. The frozen ViT~\cite{Vit} provides a shared feature space for estimating class prototypes independently of those classifier updates.

\noindent
\textbf{Continual Learning under Data Poisoning (CLDP).}
BrainWash showed that poisoning the current task can induce forgetting of earlier tasks even with regularization or replay~\cite{Brainwash}. Backdoor attacks have also been studied in prompt-based continual learning~\cite{AttackPrompt}.
Hu and Duan analyze convergence under poisoning and derive defenses for infrequent attacks or bounded perturbations~\cite{hu2026theory}.
For continual learning with noisy labels, Luo and Jiang use feature-label agreement to select replay examples and recover supervision through pseudo-labeling~\cite{luo2023solving}. CNLDD accounts for distribution shifts between historical and incoming data and reweights examples under instance-dependent label noise~\cite{DBLP:journals/pami/LuoCZG26}. RACE combines noise-aware adaptation with clustering-based label correction in a replay-free setting~\cite{YANG2025113783}.
We study class-incremental learning under label replacement using only current-task data. We screen samples with class prototypes and use the selected trusted examples to form class-specific reference gradients. Alignment with these gradients determines which candidate pseudo-labels to accept and how much weight to give the recovered examples.

\noindent
\textbf{Sample Filtering and Recovery.}
In continual learning with noisy labels, Self-Purified Replay uses graph centrality to select examples for its replay buffer~\cite{Kim_2021_ICCV}.
In fine-grained image classification, ProtoSimi uses both image-level and part-level similarities to class prototypes to identify and correct mislabeled examples~\cite{Shen2024}.
AGRA evaluates a training label by comparing the gradient it induces for an individual example with the gradient of a comparison batch. It can also evaluate an alternative label using the same criterion~\cite{10.1007/978-3-031-43412-9_14}.
Our recovery rule uses a class-specific reference for this comparison: for each candidate label, we measure gradient alignment with trusted examples from the corresponding class.


\begin{figure*}[t]
    \centering
    \includegraphics[width=0.99\textwidth,keepaspectratio]{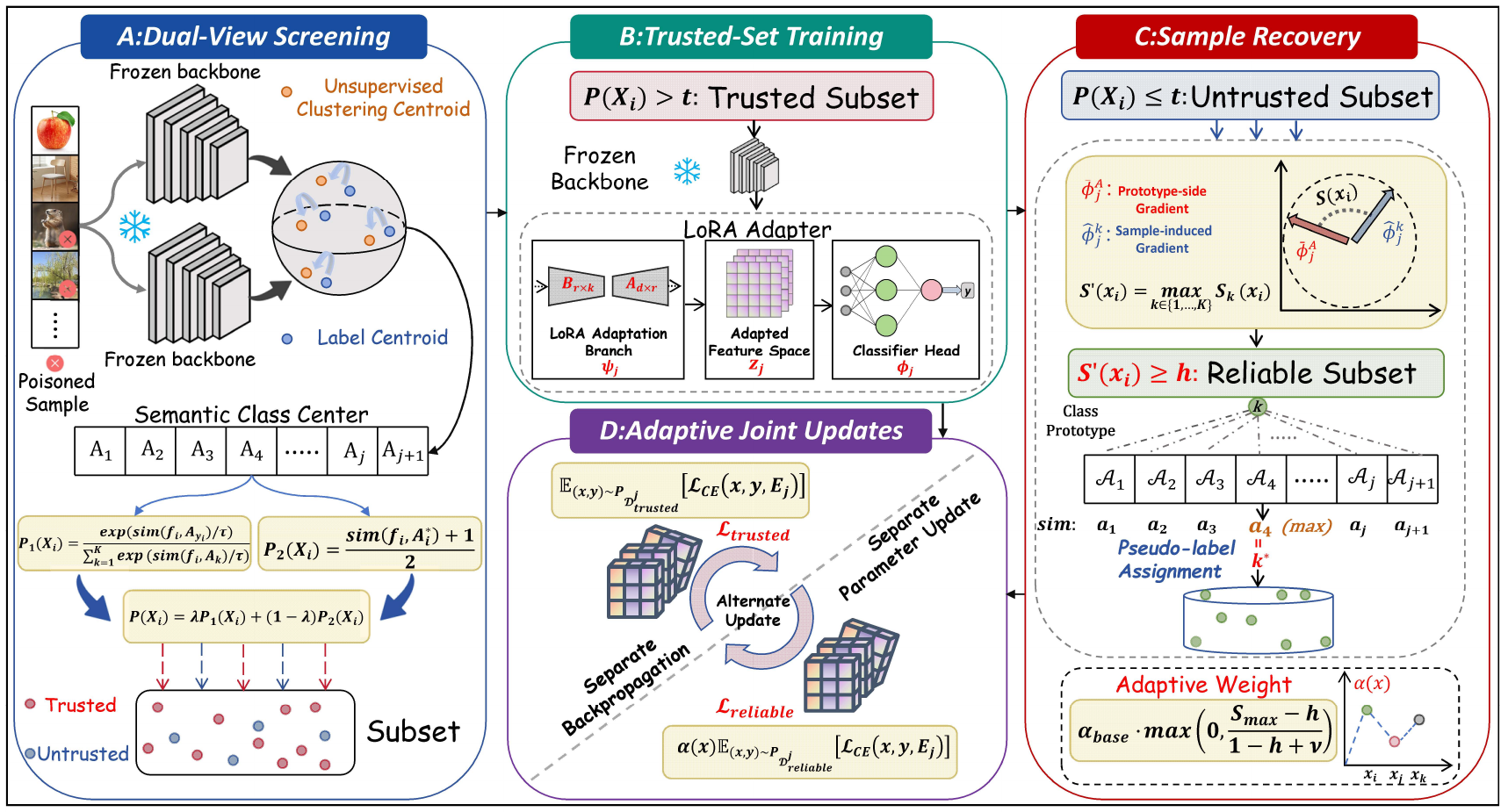}
    \caption{Overview of the proposed framework.
    \textbf{(A) Dual-View Screening.} Spherical clustering on normalized features from a frozen ViT discovers semantic prototypes. Label-consistency confidence ($P_1$) and semantic nearest-prototype confidence ($P_2$) jointly split samples into trusted and untrusted subsets.
    \textbf{(B) Trusted-Set Training.} We train the current LoRA expert on trusted samples and compute class-specific reference gradients from them.
    \textbf{(C) Sample Recovery.} Gradient alignment identifies recoverable samples in the untrusted subset. Each recovered sample receives a pseudo-label from its nearest class prototype.
    \textbf{(D) Adaptive Joint Updates.} The LoRA expert alternates between updates on trusted and recovered samples using separate backpropagation steps. Recovered samples receive adaptive reliability weights.}
    \label{fig:poison_credibility}
    \vspace{-10pt}
\end{figure*}

\section{Methodology}

\subsection{Problem Statement}

In CL, a model is trained on a sequence of tasks in an incremental manner, where knowledge from earlier tasks is typically not fully accessible during subsequent training stages. Formally, we consider a task stream $\mathcal{T} = \{t_1, \ldots, t_n\}$, where each task $t_j$ is associated with a training set $\mathcal{D}_j = \{(\mathbf{x}_c, {y}_c)\}_{c=1}^{n_j}$. Here, $\mathbf{x}_c \in \mathcal{X}$ denotes an input image and ${y}_c \in \mathcal{Y}$ represents its corresponding class annotation, with $n_j$ indicating the number of samples in $\mathcal{D}_j$. In standard CL settings, each task provides clean samples, and the primary challenge is to alleviate catastrophic forgetting while preserving performance on previously learned tasks. 

In class-incremental learning with data poisoning, each task dataset $\mathcal{D}_j$ is partially corrupted by an unknown poisoning algorithm $\mathcal{A}_j$, producing a poisoned subset $\tilde{\mathcal{D}}_j$. The objective at task $t_j$ is to identify poisoned samples while maintaining high performance on all data. After the final task $t_n$, the model is evaluated on the complete test set. We instantiate $\mathcal{A}_j$ as label-replacement poisoning, the standard robustness benchmark, where corrupted labels constitute the primary threat to task-specific supervision under a frozen backbone. The defender has no knowledge of $\mathcal{A}_j$, the poisoning ratio, or the identities of poisoned samples.

\subsection{LoRA-based Dynamic Expansion Model}
\label{subsec:cl_framework}

LoRA-based methods have demonstrated strong effectiveness in continual learning (CL), albeit often with non-negligible computational overhead \cite{CLText_DDPM}. Motivated by their success, we employ a LoRA-based architecture in our framework. Specifically, let $F_{\theta}:\mathcal{X}\rightarrow\mathcal{Z}'$ denote a pretrained ViT backbone, where $\mathcal{X}$ and $\mathcal{Z}'$ correspond to the input space and the backbone feature space, respectively. For each newly arriving task $t_j$, we create a new task-specific expert $E_j$, consisting of a LoRA adaptation branch together with a separate classifier head, as shown in Fig.~\ref{fig:poison_credibility}(B).

Let us define $L$ as the total number of representation layers within the backbone $F_{\theta}$ and ${\bf W}^l_{\theta}$ denotes the parameter weight matrix of the $l$-th representation layer of the backbone $F_{\theta}$. With LoRA~\cite{hu2022lora}, the feature extraction process at the $l$-th representation layer is expressed as:
\begin{equation}
\begin{aligned}
{\bf h}^l = {\bf W}^l_{\theta} {\bf h}^{l-1} + \Delta{\bf W}^l_j {\bf h}^{l-1},
\qquad
\Delta{\bf W}^l_j={\bf A}^l_j{\bf B}^l_j\,,
\end{aligned}
\end{equation}
\noindent where ${\bf B}^l_j\in\mathbb{R}^{r\times k}$ and ${\bf A}^l_j\in\mathbb{R}^{d\times r}$ represent the down-projection and up-projection matrices of the $l$-th representation layer, respectively, and $r\leq \min(d,k)$ specifies the low-rank dimension. ${\bf h}^{l-1}$ denotes the output from the $l-1$-th representation layer. In addition, each expert module $E_j$ involves a local classifier head $F_{\phi_j}:\mathcal{Z}\rightarrow\mathcal{Y}$, where $\mathcal{Z}$ denotes the feature space produced by the LoRA-based transformation and $\mathcal{Y}$ is the output prediction space. To simplify the notation, let us define ${\bf z}= F_{\theta,\psi_j}({\bf x})$ as the feature extraction process of all LoRA modules of the expert $E_j$, where ${\bf z}$ is the class token and $\psi_j$ denotes all LoRA parameters of the expert $E_j$. The prediction process of the expert $E_j$ is defined as ${\bf y} = F_{\phi_j}( F_{\theta,\psi_j}({\bf x}))$. 

\noindent
\textBF{Base Training Objective.} Beyond the task-specific cross-entropy loss in Eq.~\eqref{eq:l_expert}, the experts are trained with a shared objective inherited from the CL-LoRA framework. For task $t_j$, this objective combines an orthogonality regularizer, a feature-distribution alignment term, and, when $j>1$, a knowledge distillation term:
\begin{equation}
\begin{aligned}
\mathcal{L}_{\mathrm{base}}
&= \mathcal{L}_{\mathrm{CE}} + \lambda_{\mathrm{orth}}\mathcal{L}_{\mathrm{orth}} + \lambda_{\mathrm{mmd}}\mathcal{L}_{\mathrm{mmd}} + \lambda_{\mathrm{kd}}\mathcal{L}_{\mathrm{KD}},
\end{aligned}
\label{eq:aux_loss}
\end{equation}
where $\mathcal{L}_{\mathrm{orth}}$ penalizes the cosine similarity between the LoRA updates of the current expert and those of the previous experts, $\mathcal{L}_{\mathrm{mmd}}$ is a maximum-mean-discrepancy term that aligns the feature distribution of the current expert with those of the most recent previous experts on the current-task data, and $\mathcal{L}_{\mathrm{KD}}$ is a temperature-scaled Kullback--Leibler divergence between the predictions of the current and previous experts. The distillation weight is decayed along the task sequence as $\lambda_{\mathrm{kd}}=\lambda_0/\sqrt{j}$, which prevents early experts from dominating later adaptation. We set $\lambda_{\mathrm{orth}}=10^{-4}$ and $\lambda_0=5.0$ in all experiments.

\noindent
\textBF{Task-ID-Free Inference.} Each expert $E_j$ produces a feature vector $\mathbf{z}_j=F_{\theta,\psi_j}(\mathbf{x})$. At inference, the features of all $j$ experts are concatenated into $\mathbf{h}=[\mathbf{z}_1;\cdots;\mathbf{z}_j]$, and a single block-diagonal classifier $\mathbf{W}$ maps $\mathbf{h}$ to the logits of all classes seen so far, i.e., $\mathbf{y}=\mathbf{W}^{\top}\mathbf{h}$. The prediction is obtained by $\arg\max$ over these logits, so no task identifier is required during evaluation.

\subsection{Dual-View Poison Sample Credibility Estimation}



Large-scale pretrained vision transformers naturally induce a semantically meaningful embedding space, where $\ell_2$-normalized features approximately lie on a unit hypersphere. In such a representation space, angular relationships are considerably more stable than Euclidean distances under feature magnitude perturbations and adversarial manipulations. This observation motivates us to perform prototype discovery directly on the spherical manifold rather than in the original Euclidean space, allowing semantic structures to be preserved even in the presence of poisoned samples.

In the Dual-View Screening stage (Fig.~\ref{fig:poison_credibility}(A)), DVPSCE identifies reliable semantic prototypes for each class. The discovered prototypes serve as stable semantic anchors that are largely insensitive to poisoning-induced representation drift. Building upon these prototypes, we further estimate the credibility of each sample from the label-consistency and semantic nearest-prototype confidence measures, respectively. By jointly considering these two signals, the proposed dual-view estimation strategy provides a more robust criterion for distinguishing trustworthy samples from potentially poisoned ones in continual learning environments. Specifically, for each training sample ${\bf x}_i$, we extract a feature representation $ \tilde{\mathbf{f}}_i = F_\theta({\bf x}_i) \in \mathbb{R}^{d}$ using the backbone $F_\theta(\cdot)$ and apply $\ell_2$ normalization, expressed as:
\begin{equation}
\begin{aligned}
\mathbf{f}_i =
    \frac{\tilde{\mathbf{f}}_i}{\|\tilde{\mathbf{f}}_i\|_2}\,.
    \label{eq:featureProcess}
\end{aligned}
\end{equation}
Thus, all features lie on the unit hypersphere. At the $j$-th task learning $t_j$, let us define $M$ as the total number of data samples within ${\mathcal{D}}_j$ 
and we can get a feature set $\mathcal{F}=\{{\bf{f}}_1,\ldots,{\bf f}_M\}$ by Eq.~\eqref{eq:featureProcess}. Since all features are
normalized, we use cosine similarity for spherical $K$-means clustering~\cite{JSSv050i10}. The cluster centers are initialized by randomly selecting $K$ features from
$\mathcal{F}$ and normalizing them by the following process:
\begin{equation}
 \begin{aligned}
    \mathbf{c}_k^{(0)}
    =
    \frac{ \tilde{\mathbf{f}}_{r_k}}{\| \tilde{\mathbf{f}}_{r_k}\|_2},
    \qquad k=1,\ldots,K\,,
\end{aligned}
\label{eq:center_init}
\end{equation}
\noindent where $K$ denotes the number of clusters, initialized according to the known task-level class cardinality. $\tilde{{\bf f}}_{r_k}$ is the feature vector of a randomly selected sample and $r_k$ is the randomly generated sample index. We perform the clustering process across multiple iterations. At iteration $t$, each feature ${\bf f}_i$ is assigned to the nearest prototype according to
cosine similarity:
\begin{equation}
\begin{aligned}
    z_i^{(t)}
    =
    \arg\max_{k\in\{1,\ldots,K\}}
    \operatorname{sim}(\mathbf{f}_i,\mathbf{c}_k^{(t)})\,,
\end{aligned}
\label{eq:assign}
\end{equation}
\noindent where $\operatorname{sim}(\mathbf{f}_i,\mathbf{c}_k^{(t)})$ is the normalized cosine similarity defined as:
\begin{equation}
\begin{aligned}
\operatorname{sim}(\mathbf{f}_i,{\bf c}_k^{(t)}) = \tfrac{1}{2}\bigl(1+{\bf f}_i^{\top}{\bf c}^{(t)}_k\bigr).
\end{aligned}
\label{eq:sim}
\end{equation}
The prototype of cluster $k$ is then updated by the normalized mean of its assigned
features:
\begin{equation}
    \begin{aligned}
    \mathbf{c}_k^{(t+1)}
    =
    \frac{\bar{\mathbf{c}}_k^{(t+1)}}
    {\|\bar{\mathbf{c}}_k^{(t+1)}\|_2}\,,
\bar{\mathbf{c}}_k^{(t+1)}
    =
    \frac{1}{|\mathcal{S}_k^{(t)}|}
    \sum_{i \in \mathcal{S}_k^{(t)} }\mathbf{f}_i\,,
    \label{eq:clusters}
    \end{aligned}
\end{equation}
\noindent where $\mathcal{S}_k^{(t)}=\{i \,|\, z_i^{(t)}=k, i = 1,\cdots, M\}$ is the feature index set that belongs class $k$ and $|\mathcal{S}_k^{(t)}|$ denotes the total number of elements within $\mathcal{S}_k^{(t)}$. We stop the iterations when the following criterion is met:
\begin{equation}
    \begin{aligned}
    \max_{k}
    \left\|
    \mathbf{c}_k^{(t+1)}-\mathbf{c}_k^{(t)}
    \right\|_2 < \epsilon\,,
    \end{aligned}
\label{eq:stop}
\end{equation}
with $\epsilon=10^{-4}$, or when the maximum number of iterations is reached. Unlike Euclidean centroids, spherical prototypes preserve angular consistency under adversarial feature scaling, making them more stable under poisoning-induced representation drift.

The clusters produced by Eq.~\eqref{eq:clusters} are unordered and do not directly correspond to semantic class labels. Therefore, we align clusters with observed labels
using bipartite matching. Let us define $n_{k,j}$ as the number of samples in cluster $k$ whose observed label
is $j$:
\begin{equation}
    \begin{aligned}
    n_{k,j}
    =
    \left|
    \{ i \in \mathcal{S}^{(t)}_k ,\ y_i=j,i= 1,\cdots,M\}
    \right|\,.
    \label{eq:clusterCount}
    \end{aligned}
\end{equation}
By using Eq.~\eqref{eq:clusterCount}, we can construct a matching score matrix:
\begin{equation}
\begin{aligned}
    \mathbf{N}\in\mathbb{R}^{K\times K},
    \qquad
    \mathbf{N}_{k,j}=n_{k,j}\,.
\end{aligned}
\label{eq:matching_matrix}
\end{equation}
Let us define $\pi : \{1,\cdots,K\} \to \{1,\cdots,K\}$ as a mapping function that represents a one-to-one matching relationship between clustered indexes and actual class indexes. The optimal one-to-one cluster-to-class mapping $\pi$ is obtained by
maximizing the total matched samples:
\begin{equation}
    \begin{aligned}
    \pi^{*}
    =
    \arg\max_{\pi\in\Pi_K}
    \sum\nolimits_{k=1}^{K} \big\{ {\bf N}_{k,\pi(k)} \big\}\,,
    \end{aligned}
\label{eq:permutation}
\end{equation}
\noindent where $\Pi_K$ denotes the permutation set of $K$ category indices. After obtaining the optimal permutation $\pi^*$ using the Hungarian algorithm, the alignment of cluster labels to actual labels can be achieved by:
\begin{equation}
\begin{aligned}
 {\Tilde y}_i = \pi^* ( z_i)\,, i=1,\cdots, M\,.
\end{aligned}
\label{eq:align}
\end{equation}
\noindent where ${z}_i$ is the assigned nearest prototype of the feature ${\bf f}_i$.

\noindent
\textBF{Purity Filtering and EMA Center Update.} For each matched pair, we compute the cluster purity $\rho_k
    =
    \frac{n_{k,\pi^{*}(k)}}{|\mathcal{S}_k|}$. If the purity $\rho_k$ is lower than a threshold $\rho_{\min}$, and the corresponding class prototype has already been
initialized, the update is discarded. This prevents unreliable or poorly formed clusters from corrupting previously
estimated class prototypes.

Otherwise, the semantic prototype of class ${\Tilde y}_k=\pi^{*}(k)$ is updated. If the class
prototype has not been initialized, we set the final class prototype as $\mathbf{A}_{{\Tilde y}_k} = \mathbf{c}_k$. If the prototype already exists, we apply exponential moving average (EMA):
\begin{equation}
\begin{aligned}
   & {\bf A}_j  \leftarrow \mu {\bf A}_j + (1-\mu){\bf c}_k\,, \\&
{\bf A}_j  \leftarrow {\bf A}_j / ||{\bf A}_j||\,,
\end{aligned}
\label{eq:ema}
\end{equation}
where $\mu\in[0,1)$ is the EMA momentum, set to $\mu=0.9$ in our implementation.
This update rule stabilizes early reliable prototypes while allowing gradual
adaptation to later feature statistics. After cluster-label matching, cluster centers are converted into class prototypes.

\noindent
\textBF{Label-Consistency Confidence.} After obtaining the final semantic class prototypes
$\{\mathbf{A}_1,\ldots,\mathbf{A}_K\}$, each sample is evaluated from two
complementary perspectives: label-consistency confidence and semantic
nearest-prototype confidence. The label-consistency confidence measures whether the feature of sample ${\bf x}_i$ is compatible
with its observed label $y_i$. We implement this by computing a temperature-scaled softmax
probability:
\begin{equation}
\begin{aligned}
P_1({\bf x}_i)
    =
    \frac{
    \exp\left(
    \operatorname{sim}(\mathbf{f}_i,\mathbf{A}_{y_i})/\tau
    \right)
    }{
    \sum_{k=1}^{K}
    \exp\left(
    \operatorname{sim}(\mathbf{f}_i,\mathbf{A}_{k})/\tau
    \right)
    }\,,      
\end{aligned}
\label{eq:p1}
\end{equation}
where $\tau>0$ is a temperature hyperparameter. A smaller $\tau$ amplifies the
difference between high- and low-similarity classes.

\noindent
\textBF{Semantic Nearest-Prototype Confidence} measures how close the sample is to its most compatible
semantic class prototype, regardless of the observed label. The nearest semantic
prototype is defined as:
\begin{equation}
\begin{aligned}
 \mathbf{A}^{*}_i
    =
    \mathbf{A}_{k_i^{*}},
    \qquad
    k_i^{*}
    =
    \arg\max_{k\in\{1,\ldots,K\}}
    \operatorname{sim}(\mathbf{f}_i,\mathbf{A}_k)\,.   
\end{aligned}
\label{eq:a_star}
\end{equation}
Based on the nearest semantic prototype ${\bf A}^\star_i$, we compute the semantic confidence as $P_2({\bf x}_i)
    = {\rm sim}
   (\mathbf{f}_i,\mathbf{A}^{*}_i)$. 
    
Since both $P_2({\bf x}_i)$ and $P_1({\bf x}_i)$ lie in a fixed range $[0,1]$, we can define the final criterion by integrating these two scores:
\begin{equation}
\begin{aligned}
 P({\bf x}_i)
    =
    \lambda P_1({\bf x}_i)
    +
    (1-\lambda)P_2({\bf x}_i)\,,  
\end{aligned}
\label{eq:p_combine}
\end{equation}
\noindent where $\lambda\in[0,1]$ controls the relative contribution of label consistency
and semantic closeness. In our implementation, we use $\lambda=0.5$ in all experiments. Given a confidence threshold $t'$, the dataset ${\mathcal{D}}_j$ at the task $t_j$ is divided into a
trusted subset $\mathcal{D}^j_{\mathrm{trusted}}
    =
    \{({\bf x}_i,y_i)\in\mathcal{D}: P({\bf x}_i)>t'\}$ and an untrusted subset $\mathcal{D}^j_{\mathrm{untrusted}}
    =
    \{({\bf x}_i,y_i)\in\mathcal{D}: P({\bf x}_i)\leq t'\}$. Samples with high confidence are considered consistent with the learned
semantic structure and are retained for reliable training, whereas samples with
low confidence are treated as potentially poisoned and filtered into the
untrusted subset.

\noindent
\textBF{Experimental Setup for Figure 1.} Figure 1 is generated on the Split CIFAR-10 benchmark under the class-incremental learning setting using the CL-LoRA framework. The backbone is a ViT-B/16 model pretrained on ImageNet-21K and remains frozen throughout continual learning. All experiments are conducted on a single NVIDIA RTX 3090 GPU with 24GB VRAM.

For the histogram analysis (left), three groups of samples are constructed, with 400 samples in each group:
(i) \emph{Clean}, where images retain their ground-truth labels;
(ii) \emph{Intra-task swap}, where labels are randomly exchanged among classes within the current task; and
(iii) \emph{Cross-task swap}, where labels are replaced by labels from other tasks.
For each sample, the label-consistency confidence $P_1$ and the joint confidence score
\[
P=\lambda P_1+(1-\lambda)P_2
\]
are computed, and their distributions are visualized as histograms.

For the scatter plot (right), representative samples are randomly selected from the three categories for visualization. Each point corresponds to one training sample represented by its $(P_1,P_2)$ confidence pair, where $P_1$ denotes the label-consistency confidence and $P_2$ denotes the semantic nearest-center confidence.

\subsection{Gradient-Coherent Sample Recovery and Optimization}

The untrusted dataset $\mathcal{D}^j_{\mathrm{untrusted}}$ contains a substantial number of poisoned samples. Directly training the model on the union of trusted and untrusted datasets may therefore degrade performance. To address this issue, we propose a GCSRO approach, which first recovers reliable training signals from potentially poisoned samples and then optimizes the model jointly on trusted samples and corrected reliable samples. This process improves the generalization ability of each expert, as described below.

\begin{algorithm}[!t]
\small
\setlength{\abovecaptionskip}{2pt}
\setlength{\belowcaptionskip}{2pt}
\caption{The learning process of the proposed framework}
\label{alg:ours}

\renewcommand{\algorithmicrequire}{\textbf{Input:}}

\renewcommand{\algorithmicensure}{\textbf{Output:}}
\begin{algorithmic}[1]
\REQUIRE Task stream $\mathcal{T}=\{t_1,\ldots,t_n\}$ with datasets $\{\mathcal{D}_i\}_{i=1}^{n}$ ($K$ classes per task), frozen ViT $F_{\theta}$, epochs $E$, thresholds $t'$, $h$, $\rho_{\min}$, EMA momentum $\mu$, fusion weight $\lambda$
\ENSURE Experts $\{E_i\}_{i=1}^{n}$, shared adapter $\psi_g$, block-diagonal classifier $W$, prototypes $\{A_k\}$
\FOR{$i = 1$ to $n$}
    \STATE // A. Dual-View Screening (prototype discovery on $\mathcal{D}_i$)
    \STATE Extract $\ell_2$-normalized frozen features of $\mathcal{D}_i$ (Eq.~\eqref{eq:featureProcess}); run spherical $K$-Means to obtain centers $\{c_k\}_{k=1}^{K}$ (Eqs.~\eqref{eq:center_init}--\eqref{eq:stop})
    \STATE Match clusters to labels by Hungarian assignment (Eqs.~\eqref{eq:matching_matrix}--\eqref{eq:align}); for each class $k$ with $\rho_k \geq \rho_{\min}$, initialize $A_k \leftarrow c_k$ or EMA-update $A_k \leftarrow \mu A_k + (1-\mu)c_k$ (Eq.~\eqref{eq:ema})
    \STATE Initialize expert $E_i=(\psi_i,\phi_i)$; reset trusted-feature and gradient buffers
    \FOR{$e = 1$ to $E$}
        \FOR{each mini-batch $\mathcal{B} \subseteq \mathcal{D}_i$}
            \STATE Compute $P=\lambda P_1+(1-\lambda)P_2$ (Eqs.~\eqref{eq:p1}--\eqref{eq:p_combine}); split $\mathcal{B}$ into trusted $\tilde{\mathcal{B}}$ ($P>t'$) and untrusted $\hat{\mathcal{B}}$
            \STATE // B. Trusted-Set Training
            \STATE Optimize $E_i$ on $\tilde{\mathcal{B}}$ with $\mathcal{L}_{\mathrm{CE}}+\lambda_{\mathrm{orth}}\mathcal{L}_{\mathrm{orth}}+\lambda_{\mathrm{mmd}}\mathcal{L}_{\mathrm{mmd}}$ (Eq.~\eqref{eq:aux_loss}), plus $\mathcal{L}_{\mathrm{KD}}$ when $i>1$
            \STATE Every $m$ batches, refresh class prototypes $\{\mathcal{A}_k\}$ and reference gradients $\{\widetilde{\phi}_j^{k}\}$ (Eq.~\eqref{eq:grad_proto})
            \STATE // C. Sample Recovery
            \FOR{each $\mathbf{x} \in \hat{\mathcal{B}}$}
                \STATE Compute $s_k=\mathrm{sim}(\nabla_{\phi_i}\mathcal{L}_{\mathrm{CE}}(\mathbf{x},k,E_i),\widetilde{\phi}_j^{k})$ $\forall k$ (Eq.~\eqref{eq:simvec})
                \IF{$\max_k s_k \geq h$}
                    \STATE Assign $k^{\star}=\arg\max_k \mathrm{sim}(F_{\theta,\psi_i}(\mathbf{x}),\mathcal{A}_k)$ (Eq.~\eqref{eq:pseudo_label}); compute $\alpha(\mathbf{x})$ (Eq.~\eqref{eq:alpha_sigmoid}); add to $\mathcal{B}^{\mathrm{rel}}$
                \ENDIF
            \ENDFOR
            \STATE // D. Adaptive Joint Updates (separate update on recovered samples)
            \STATE Optimize $E_i$ on $\mathcal{B}^{\mathrm{rel}}$ with $\alpha(\mathbf{x})\,\mathcal{L}_{\mathrm{CE}}$ (Eq.~\eqref{eq:total_compact})
        \ENDFOR
    \ENDFOR
    \STATE Archive $E_i$; extend the block-diagonal classifier $W$ with the new-class weights
\ENDFOR
\end{algorithmic}
\end{algorithm}

In the Trusted-Set Training stage (Fig.~\ref{fig:poison_credibility}(B)), we first train the current expert $E_j$ on the trusted subset ${\mathcal{D}}^j_{\rm trusted}$ identified by DVPSCE. The cross-entropy objective is
\begin{equation}
\begin{aligned}
\mathcal{L}_{\rm expert} &= 
\mathbb{E}_{({\bf x},\,y)\,\sim P_{\mathcal{D}^j_{\rm trusted}} }
    \Big[ {\mathcal{L}}_{\rm CE}({\bf x},y, E_j) \Big]\,,
\end{aligned}
\label{eq:l_expert}
\end{equation}
\noindent where $P_{\mathcal{D}^j_{\rm trusted}}$ denotes the distribution of the trusted dataset and $L_{\rm CE}(\cdot,\cdot)$ is the cross-entropy loss defined as:
\begin{equation}
    \begin{aligned}
{\mathcal{L}}_{\rm CE}({\bf x},y, E_j)
&= \sum\nolimits_{s=1}^{K}\Bigl\{-F_{\rm one}(y)[s]\\
&\qquad\times\log\bigl(F_{\phi_j}(F_{\theta,\psi_j}({\bf x}))[s]\bigr)\Bigr\},
    \end{aligned}
\label{eq:l_ce}
\end{equation}
\noindent where $F_{\rm one}(\cdot)$ is a function that returns the class label to a one-hot vector. $F_{\rm one}(y)[s]$ and $F_{\phi_j}( F_{\theta,\psi_j}({\bf x})) [s]$ denote the $s$-th dimension of the one-hot class label and the prediction produced by the expert $E_j$. 

\noindent
\textBF{Sample Recovery (Stage 1).} As shown in Fig.~\ref{fig:poison_credibility}(C), for each sample $({\bf x}_i, {y}_i)$ from ${\mathcal{D}}^j_{\rm untrusted}$, we treat the
prototype label $W_k$ as a candidate label and compute the
corresponding pseudo-loss ${\mathcal{L}_{\rm CE}}({\bf x}_i,W_k,E_j)$, where $k=1,\cdots,K$. The sample-side gradient with respect to the parameters $\phi_j$ is calculated by ${\hat \phi_j}^k = \nabla_{\phi_j}{\mathcal{L}_{\rm CE}}({\bf x}_i,W_k,E_j)$. The prototype-side gradient is the mean gradient computed over all
trusted samples of class $k$:
\begin{equation}
\begin{aligned}
  \Tilde{\phi}^k_j 
  &= \frac{1}{| {\mathcal{D}}^{j,k}_{\rm trusted} |}\times\sum\nolimits_{({\bf x}_i,\,y_i)\,\in\, {\mathcal{D}}^{j,k}_{\rm trusted} }\big\{ \nabla_{\phi_j}{\mathcal{L}_{\rm CE}}({\bf x}_i,W_k,E_j) \big\}\,.
  \label{eq:grad_proto}
\end{aligned}
\end{equation}
The gradient $\Tilde{\phi}^k_j $ characterizes the canonical update direction for
class $k$ under the current model, and serves as a reference signal for
assessing whether $W_k$ is compatible with that class $k$. The gradient alignment between the candidate sample ${\bf x}_i$ and prototype
${\mathcal{A}}_k$ is quantified via cosine similarity $S_k({\bf x}_i) = {\rm sim}( {\hat \phi}^k_j, {\Tilde \phi}^k_j)$. Evaluating the gradient discrepancy for all $K$ classes yields the per-class
similarity vector:
\begin{equation}
  \mathbf{S}({\bf x}_i)
  = \bigl\{S_1({\bf x}_i),\; S_2({\bf x}_i),\; \dots,\; S_K({\bf x}_i)\bigr\}\,.
  \label{eq:simvec}
\end{equation}
A high value of $S_k({\bf x}_i)$ indicates that treating ${\bf x}_i$ as belonging to class $k$
would produce a gradient update strongly aligned with the expected update
direction for that class. It can represent a robust signal of label-feature compatibility.
Conversely, a uniformly low $\mathbf{S}({\bf x}_i)$ suggests that ${\bf x}_i$ is
incompatible with all known classes, pointing to poisoning or extreme noise. Therefore, we further filter out high-risk samples from the untrusted dataset by:
\begin{equation}
\begin{aligned}
{\mathcal{D}}^j_{\rm reliable} = \big\{ {\bf x}_i \,\big|\,
&S'({\bf x}_i) \ge h,{\bf x}_i \in {\mathcal{D}}^j_{\rm untrusted} \big\}\,,
\end{aligned}
\label{eq:reliable_set}
\end{equation}
\noindent
where $h$ is a threshold and $S'({\bf x}_i)$ is the maximum similarity score $S'({\bf x}_i)
  = \max_{k \in \{1,\dots,K\}} \{ S_k({\bf x}_i) \}$. If $S'({\bf x}_i) < h$, the sample's gradient is severely misaligned with every class prototype regardless of the assumed label. This indicates that ${\bf x}_i$ is either a strongly poisoned example or an extreme noise outlier and remains in the untrusted dataset ${\mathcal{D}}^j_{\rm untrusted}$. If $S'({\bf x}_i) \geq h$, the sample is admitted to the reliable set ${\mathcal{D}}^j_{\rm reliable}$ and proceeds to pseudo-label assignment. Specifically, we assign the most appropriate pseudo-label for ${\bf x}_i$ by comparing the discrepancy between its representation and each class prototype:
\begin{equation}
\begin{aligned}
k^\star =
 \arg\max_{k=1,\cdots,K}
    \big\{ {\rm sim}( F_{\theta,\psi_j}({\bf x}_i), {\mathcal{A}}_k ) \big\}\,,
\end{aligned}
\label{eq:pseudo_label}
\end{equation}
\noindent where $k^\star$ is the assigned pseudo-label for the data ${\bf x}_i$.

\noindent
\textBF{Adaptive Joint Updates (Stage 2).} As shown in Fig.~\ref{fig:poison_credibility}(D), we fine-tune the expert $E_j$ with separate backpropagation and parameter updates for trusted and recovered samples. The trusted-sample training step provides the features and reference gradients used for pseudo-label assignment. Separate updates keep the recovered-sample gradients from mixing directly with the trusted-sample gradients. We apply adaptive reliability weights to the recovered samples in ${\mathcal{D}}^j_{\rm reliable}$. The two loss functions are
\begin{equation}
\begin{aligned}
{\mathcal{L}}_{\rm trusted}
&= \mathbb{E}_{({\bf x},\,y)\,\sim P_{\mathcal{D}^j_{\rm trusted}}}
\big[{\mathcal{L}}_{\rm CE}({\bf x}, y, E_j)\big],\\
{\mathcal{L}}_{\rm reliable}
&= \mathbb{E}_{({\bf x},\,y)\,\sim P_{\mathcal{D}^j_{\rm reliable}}}
\big[\alpha({\bf x}) \times {\mathcal{L}}_{\rm CE}({\bf x}, y, E_j)\big],
  \label{eq:total_compact}
\end{aligned}
\end{equation}
\noindent where $\alpha({\bf x})$ denotes the adaptive weight for each sample, calculated based on its maximum gradient similarity score
$S'({\bf x})$:
\begin{equation}
\alpha({\bf x}) = \alpha_{\text{base}}\,{\rm clip}\bigl((S_{\max}-h)/(1-h+\nu),\,0,\,1\bigr),
\label{eq:alpha_sigmoid}
\end{equation}
\noindent where $\nu > 0$ controls sharpness and ${\alpha}_{\rm base}$ is the base weight. ${\rm clip}(\cdot)$ is a function that crops the value within the range $[0,1]$. $S_{\rm max}=S'({\bf x})$ denotes the maximum gradient similarity of the sample across all candidate categories. The trusted loss ${\mathcal{L}}_{\rm trusted}$ and reliable loss ${\mathcal{L}}_{\rm reliable}$ are used to alternately optimize the current expert. This sample adaptive weighting process defined in Eq.~\eqref{eq:alpha_sigmoid} has the following desirable properties:
\begin{itemize}
  \item Samples with $S'({\bf x})\to 1$ yield $\alpha \to \alpha_{\rm base}(1-h)/(1-h+\nu)$, contributing almost fully to fine-tuning on par with trusted samples.
  \item Samples with $S'({\bf x}) \approx h$ (borderline cases) receive $\alpha \approx 0$ and are strongly down-weighted, reducing the risk of introducing label noise.
\end{itemize}

\noindent
\textbf{Algorithm Pseudocode of the Proposed Framework.} Algorithm~\ref{alg:ours} summarizes the pipeline: per-task prototype discovery in
the frozen feature space, followed by trust-aware training with gradient-guided
pseudo-labeling. The backbone remains frozen throughout; only current-task data
is accessible at each stage.

\section{Theoretical Analysis}
\label{sec:theory}

Prior analysis of noisy data streams identifies label noise and distribution shift as factors in cumulative generalization error~\cite{DBLP:journals/pami/LuoCZG26}. Here we derive guarantees for prototype estimation and gradient-based sample recovery within a contaminated task, then combine them into a robustness result for the proposed framework.

\subsection{Notation and Assumptions}
\label{subsec:assumptions}

All feature vectors are $\ell_2$-normalized so that they reside on the unit
hypersphere $\mathbb{S}^{d-1}=\{\mathbf{v}\in\mathbb{R}^d:\|\mathbf{v}\|_2=1\}$.
The cosine similarity between two unit vectors is written as
\begin{equation}
    \operatorname{sim}(\mathbf{u},\mathbf{v})
    =
    \frac{1+\mathbf{u}^{\top}\mathbf{v}}{2}
    \in[0,1],
    \label{eq:cosine_def}
\end{equation}
which is the affine rescaling of the standard inner product used in DVPSCE.
Because $\|\mathbf{u}-\mathbf{v}\|_2^2=2-2\mathbf{u}^{\top}\mathbf{v}$ for
unit vectors, smaller Euclidean distance and larger cosine similarity are
equivalent orderings.

Let $\mathbf{a}_k^\star\in\mathbb{S}^{d-1}$ denote the latent (unobserved)
clean semantic center of class $k$, $k=1,\ldots,K$. The training set
$\mathcal{D}_j$ for task $t_j$ contains $M$ samples, among which a fraction
$\varepsilon_p$ are poisoned by the unknown algorithm $\mathcal{A}_j$. We
adopt the following assumptions throughout.

\begin{assumption}[Spherical class concentration]
\label{asm:concentration}
For any clean sample $\mathbf{x}_i$ from class $k$, the normalized backbone
feature $\mathbf{f}_i=F_\theta(\mathbf{x}_i)/\|F_\theta(\mathbf{x}_i)\|_2$
satisfies
\begin{equation}
    \Pr\!\left(\|\mathbf{f}_i-\mathbf{a}_k^\star\|_2\leq\delta\right)
    \geq 1-\eta,
\end{equation}
where $\delta>0$ is the within-class concentration radius and
$\eta\in[0,1)$ is a small failure probability.
\end{assumption}

\begin{assumption}[Inter-class angular separation]
\label{asm:separation}
For any two distinct classes $k\neq q$, the latent semantic centers satisfy
\begin{equation}
    \|\mathbf{a}_k^\star-\mathbf{a}_q^\star\|_2\geq\gamma,
    \qquad \gamma>4\delta.
\end{equation}
\end{assumption}

\begin{assumption}[Bounded poisoning ratio]
\label{asm:poisoning}
The fraction of poisoned samples per class is bounded:
\begin{equation}
    \varepsilon_p < \tfrac{1}{2}.
\end{equation}
\end{assumption}

\begin{assumption}[Poisoned feature dispersion]
\label{asm:poison_dispersion}
The normalized feature $\mathbf{f}_i$ of a poisoned sample from class $k$
satisfies $\|\mathbf{f}_i - \mathbf{a}_k^\star\|_2 > \delta$. In particular,
poisoned features may be arbitrarily located on $\mathbb{S}^{d-1}$.
\end{assumption}

\begin{assumption}[Gradient concentration of trusted class gradients]
\label{asm:grad_concentration}
Let $\boldsymbol{\phi}_k^\star$ denote the unit-norm latent gradient direction
for class $k$ under the true data distribution. For the empirical prototype
gradient $\widetilde{\boldsymbol{\phi}}_j^k$ computed from the trusted set
$\mathcal{D}^{j,k}_{\mathrm{trusted}}$,
\begin{equation}
    \left\|\widetilde{\boldsymbol{\phi}}_j^k
    -\boldsymbol{\phi}_k^\star\right\|_2\leq\xi,
\end{equation}
where $\xi>0$ is a small estimation error that decreases as
$|\mathcal{D}^{j,k}_{\mathrm{trusted}}|\to\infty$.
\end{assumption}

\begin{assumption}[Gradient inter-class separation]
\label{asm:grad_separation}
The latent gradient directions are well-separated across classes:
\begin{equation}
    \operatorname{sim}\!\left(\boldsymbol{\phi}_k^\star,
    \boldsymbol{\phi}_q^\star\right)
    \leq s_{\mathrm{out}},
    \qquad k\neq q,
\end{equation}
and for a clean sample $\mathbf{x}_i$ of class $k$, the hypothesis gradient
satisfies
\begin{equation}
    \operatorname{sim}\!\left(\widehat{\boldsymbol{\phi}}_j^k,
    \boldsymbol{\phi}_k^\star\right)
    \geq s_{\mathrm{in}},
\end{equation}
with $s_{\mathrm{in}}>s_{\mathrm{out}}+2\xi$.
\end{assumption}

Assumptions~\ref{asm:concentration}--\ref{asm:poison_dispersion} encode that
the pretrained ViT backbone produces semantically concentrated and angularly
separated class representations. Assumptions~\ref{asm:grad_concentration}
and~\ref{asm:grad_separation} formalize that the gradient landscape exhibits
analogous class-discriminative structure, which is a standard property of
well-trained classification models.

\subsection{Theoretical Guarantees for DVPSCE}
\label{subsec:theory_DVPSCE}

\subsubsection{Stability of Spherical Prototype Estimation}

We first show that the normalized mean of concentrated features yields a
prototype close to the latent semantic center.

\begin{lemma}[Spherical prototype stability]
\label{lem:proto_stability}
Let $\mathcal{C}_k\subset\mathbb{S}^{d-1}$ be a set of clean feature vectors
satisfying $\|\mathbf{f}_i-\mathbf{a}_k^\star\|_2\leq\delta$ for all
$\mathbf{f}_i\in\mathcal{C}_k$. Define the normalized empirical prototype
\begin{equation}
    \widehat{\mathbf{a}}_k
    =
    \frac{\bar{\mathbf{f}}_k}{\|\bar{\mathbf{f}}_k\|_2},
    \qquad
    \bar{\mathbf{f}}_k
    =
    \frac{1}{|\mathcal{C}_k|}\sum_{\mathbf{f}_i\in\mathcal{C}_k}\mathbf{f}_i.
\end{equation}
Then
\begin{equation}
    \|\widehat{\mathbf{a}}_k-\mathbf{a}_k^\star\|_2
    \leq
    \frac{2\delta}{1-\delta}.
    \label{eq:proto_bound}
\end{equation}
\end{lemma}

\begin{proof}
By convexity of the $\ell_2$-ball and the triangle inequality applied to
$\bar{\mathbf{f}}_k = |\mathcal{C}_k|^{-1}\sum_i \mathbf{f}_i$,
\begin{equation}
    \|\bar{\mathbf{f}}_k-\mathbf{a}_k^\star\|_2
    \leq
    \frac{1}{|\mathcal{C}_k|}
    \sum_{\mathbf{f}_i\in\mathcal{C}_k}
    \|\mathbf{f}_i-\mathbf{a}_k^\star\|_2
    \leq
    \delta.
\end{equation}
Since $\|\mathbf{a}_k^\star\|_2=1$, the reverse triangle inequality gives
\begin{equation}
    \|\bar{\mathbf{f}}_k\|_2
    \geq
    \|\mathbf{a}_k^\star\|_2 - \|\bar{\mathbf{f}}_k-\mathbf{a}_k^\star\|_2
    \geq
    1-\delta > 0.
\end{equation}
For any $\mathbf{v}\in\mathbb{R}^d$ with $\|\mathbf{v}\|_2\geq c>0$ and any
$\mathbf{u}\in\mathbb{S}^{d-1}$, the standard inequality
$\big\|\mathbf{v}/\|\mathbf{v}\|_2-\mathbf{u}\big\|_2
\leq 2\|\mathbf{v}-\mathbf{u}\|_2/\|\mathbf{v}\|_2$
holds. Applying this with $\mathbf{v}=\bar{\mathbf{f}}_k$ and
$\mathbf{u}=\mathbf{a}_k^\star$,
\begin{equation}
    \|\widehat{\mathbf{a}}_k-\mathbf{a}_k^\star\|_2
    \leq
    \frac{2\|\bar{\mathbf{f}}_k-\mathbf{a}_k^\star\|_2}
    {\|\bar{\mathbf{f}}_k\|_2}
    \leq
    \frac{2\delta}{1-\delta}.
\end{equation}
\end{proof}

\begin{remark}
When $\delta\ll 1$, the bound $2\delta/(1-\delta)\approx 2\delta$ is tight.
This confirms that the spherical prototype closely tracks the true semantic
center whenever the pretrained backbone produces well-concentrated features,
which is empirically verified for ViTs pretrained on large-scale datasets.
\end{remark}

\subsubsection{Correctness of Cluster-to-Class Assignment}

\begin{proposition}[Correct cluster assignment for clean samples]
\label{prop:assignment}
Under Assumptions~\ref{asm:concentration} and~\ref{asm:separation}, with
probability at least $1-\eta$, any clean sample $\mathbf{x}_i$ from class $k$
is assigned to the cluster whose center is closest to $\mathbf{a}_k^\star$
rather than to any other class center, provided that each cluster center
$\mathbf{c}_k$ satisfies $\|\mathbf{c}_k - \mathbf{a}_k^\star\|_2 \leq
2\delta/(1-\delta)$.
\end{proposition}

\begin{proof}
By Assumption~\ref{asm:concentration}, with probability at least $1-\eta$,
\begin{equation}
    \|\mathbf{f}_i-\mathbf{a}_k^\star\|_2\leq\delta.
\end{equation}
Let $\mathbf{c}_k$ be any cluster center satisfying
$\|\mathbf{c}_k-\mathbf{a}_k^\star\|_2\leq 2\delta/(1-\delta)$. Then
\begin{equation}
\begin{aligned}
    \|\mathbf{f}_i-\mathbf{c}_k\|_2
    &\leq \|\mathbf{f}_i-\mathbf{a}_k^\star\|_2+\|\mathbf{a}_k^\star-\mathbf{c}_k\|_2\\
    &\leq \delta + \frac{2\delta}{1-\delta}
    = \frac{3\delta-\delta^2}{1-\delta}.
\end{aligned}
\end{equation}
For any other cluster center $\mathbf{c}_q$, $q\neq k$, by
Assumption~\ref{asm:separation} and the triangle inequality,
\begin{equation}
\begin{aligned}
    \|\mathbf{f}_i-\mathbf{c}_q\|_2
    &\geq \|\mathbf{a}_k^\star-\mathbf{a}_q^\star\|_2
    -\|\mathbf{f}_i-\mathbf{a}_k^\star\|_2\\
    &\quad -\|\mathbf{c}_q-\mathbf{a}_q^\star\|_2
    \geq \gamma - \delta - \frac{2\delta}{1-\delta}.
\end{aligned}
\end{equation}
Since $\gamma>4\delta$ and $\delta<1$, one can verify that
\begin{equation}
    \gamma - \delta - \frac{2\delta}{1-\delta}
    >
    \frac{3\delta-\delta^2}{1-\delta},
\end{equation}
which simplifies to $\gamma(1-\delta)>5\delta-4\delta^2$, a condition
satisfied under $\gamma>4\delta$ for $\delta\in(0,1/2)$. Hence,
$\|\mathbf{f}_i-\mathbf{c}_k\|_2 < \|\mathbf{f}_i-\mathbf{c}_q\|_2$ for all
$q\neq k$. Since cosine similarity is a monotone decreasing function of
Euclidean distance on $\mathbb{S}^{d-1}$, the assignment
$z_i = \arg\max_k\operatorname{sim}(\mathbf{f}_i,\mathbf{c}_k)$ correctly
maps $\mathbf{x}_i$ to cluster $k$.
\end{proof}

\subsubsection{Reliability of Purity Filtering}

\begin{proposition}[Purity filtering suppresses poisoned prototype updates]
\label{prop:purity}
Under Assumptions~\ref{asm:concentration}--\ref{asm:poison_dispersion}, if
the poisoning ratio $\varepsilon_p < 1/2$, then the cluster purity
\begin{equation}
    \rho_k
    =
    \frac{n_{k,\pi^\star(k)}}{|\mathcal{S}_k|}
\end{equation}
satisfies $\rho_k > 1/2$ in expectation. Consequently, setting
$\rho_{\min}\in(1/2, 1)$ ensures that only clusters dominated by a single
clean class trigger prototype updates, preventing poisoned minority components
from corrupting the semantic centers $\{\mathbf{A}_k\}$.
\end{proposition}

\begin{proof}
By Proposition~\ref{prop:assignment}, each clean sample is assigned to its
correct cluster with probability $1-\eta$. Among the $M_k$ samples nominally
belonging to class $k$, a fraction $\varepsilon_p<1/2$ are poisoned.
Therefore, the expected number of correctly assigned clean samples in cluster
$k$ is at least $(1-\varepsilon_p)(1-\eta)M_k$, while the maximum number of
other-class samples assigned to cluster $k$ (whether clean or poisoned) is
bounded. Formally, using the separation of Assumption~\ref{asm:separation},
any sample from class $q\neq k$ lies at Euclidean distance at least
$\gamma - \delta - 2\delta/(1-\delta)>0$ from $\mathbf{c}_k$, making
cross-class assignment an atypical event for small $\delta$. Hence the
dominant contribution to $|\mathcal{S}_k|$ comes from class-$k$ clean samples,
giving $\rho_k > 1/2$ in expectation. When $\rho_k < \rho_{\min}$, the update
step is skipped, so no unreliable cluster can overwrite a previously
well-estimated center.
\end{proof}

\subsubsection{Convergence of EMA Center Update}

\begin{lemma}[EMA prototype convergence on the sphere]
\label{lem:ema_convergence}
Let $\mathbf{A}_k^{(0)}$ be an initialized center satisfying
$\|\mathbf{A}_k^{(0)}-\mathbf{a}_k^\star\|_2\leq\Delta_0$. After $T$ EMA
updates with momentum $\mu\in[0,1)$ and each incoming cluster center
$\mathbf{c}_k^{(\tau)}$ satisfying
$\|\mathbf{c}_k^{(\tau)}-\mathbf{a}_k^\star\|_2\leq\Delta_c$ (whenever purity
filtering passes), the updated center satisfies
\begin{equation}
\begin{aligned}
    \left\|\mathbf{A}_k^{(T)}-\mathbf{a}_k^\star\right\|_2
   & \leq
    C(\mu,\Delta_0,\Delta_c)
    :=
    \mu^T\Delta_0 \\&+ (1-\mu^T)\frac{2\Delta_c}{1-\mu^T\cdot\Delta_c}\,.
    \end{aligned}
\end{equation}
In particular, as $T\to\infty$, $\|\mathbf{A}_k^{(T)}-\mathbf{a}_k^\star\|_2$
converges to a quantity of order $\Delta_c$, where
$\Delta_c\leq 2\delta/(1-\delta)$ by Lemma~\ref{lem:proto_stability}.
\end{lemma}

\begin{proof}
Let $e^{(\tau)}=\|\mathbf{A}_k^{(\tau)}-\mathbf{a}_k^\star\|_2$. Before
normalization, the unnormalized update is
$\mathbf{v}^{(\tau+1)}=\mu\mathbf{A}_k^{(\tau)}+(1-\mu)\mathbf{c}_k^{(\tau)}$.
By the triangle inequality,
\begin{align}
    \|\mathbf{v}^{(\tau+1)}-\mathbf{a}_k^\star\|_2
    &\leq
    \mu\|\mathbf{A}_k^{(\tau)}-\mathbf{a}_k^\star\|_2
    +
    (1-\mu)\|\mathbf{c}_k^{(\tau)}-\mathbf{a}_k^\star\|_2
    \notag\\
    &\leq
    \mu e^{(\tau)} + (1-\mu)\Delta_c.
\end{align}
Moreover,
$\|\mathbf{v}^{(\tau+1)}\|_2\geq 1-\|\mathbf{v}^{(\tau+1)}-\mathbf{a}_k^\star\|_2
\geq 1-\mu e^{(\tau)}-(1-\mu)\Delta_c$.
Applying the normalization bound as in Lemma~\ref{lem:proto_stability},
\begin{equation}
    e^{(\tau+1)}
    \leq
    \frac{2(\mu e^{(\tau)}+(1-\mu)\Delta_c)}
    {1-\mu e^{(\tau)}-(1-\mu)\Delta_c}.
\end{equation}
For small errors ($e^{(\tau)}, \Delta_c \ll 1$), this recurrence is
well-approximated by the linear map $e^{(\tau+1)}\leq \mu e^{(\tau)}+(1-\mu)\Delta_c$,
which converges geometrically to $\Delta_c$ as $\tau\to\infty$. The exact
bound follows by unrolling the recurrence over $T$ steps.
\end{proof}

\subsubsection{Separation of Clean and Poisoned Samples by Confidence Score}

\begin{proposition}[Confidence-based sample separation]
\label{prop:confidence_separation}
Suppose the semantic centers $\{\mathbf{A}_k\}$ are $\Delta$-close to the
latent clean centers $\{\mathbf{a}_k^\star\}$, i.e.,
$\|\mathbf{A}_k-\mathbf{a}_k^\star\|_2\leq\Delta$ for all $k$. Define the
semantic margin of a clean sample $\mathbf{x}_i$ from class $k$ as
\begin{equation}
    m_c(\mathbf{x}_i)
    =
    \operatorname{sim}(\mathbf{f}_i,\mathbf{A}_k)
    -
    \max_{q\neq k}\operatorname{sim}(\mathbf{f}_i,\mathbf{A}_q),
\end{equation}
and for a poisoned sample with corrupted label $y_i$, define
\begin{equation}
    m_p(\mathbf{x}_i)
    =
    \max_{q\neq y_i}\operatorname{sim}(\mathbf{f}_i,\mathbf{A}_q)
    -
    \operatorname{sim}(\mathbf{f}_i,\mathbf{A}_{y_i}).
\end{equation}
Under Assumptions~\ref{asm:concentration}--\ref{asm:poison_dispersion} and for
sufficiently small $\delta$ and $\Delta$, we have $m_c(\mathbf{x}_i)>0$ for
clean samples and $m_p(\mathbf{x}_i)>0$ for poisoned samples whose features
are displaced beyond the clean concentration ball. Consequently, for
sufficiently small $\tau$:

\noindent
\textnormal{(i)} The label-consistency confidence $P_1$ satisfies
\begin{equation}
    P_1(\mathbf{x}_i) \geq \frac{1}{1+(K-1)e^{-m_c/(\tau)}}
    \quad (\text{clean samples}),
\end{equation}
\begin{equation}
    P_1(\mathbf{x}_i) \leq \frac{1}{1+e^{m_p/(\tau)}}
    \quad (\text{poisoned samples}).
\end{equation}

\noindent
\textnormal{(ii)} There exists a threshold $t^\star\in(0,1)$ such that for
all clean samples $P(\mathbf{x}_i)>t^\star$ and for all poisoned samples
$P(\mathbf{x}_i)\leq t^\star$.
\end{proposition}

\begin{proof}
\textbf{Part (i).} Recall $\operatorname{sim}(\mathbf{u},\mathbf{v})=(1+\mathbf{u}^\top\mathbf{v})/2\in[0,1]$.
For a clean sample from class $k$, since $m_c(\mathbf{x}_i)>0$, since $m_c$ is defined directly in the normalized similarity space of
Eq.~\eqref{eq:cosine_def}, the logit associated with the true label satisfies
$\mathrm{sim}(f_i, A_k)/\tau \ge \mathrm{sim}(f_i, A_q)/\tau + m_c/\tau$
for all $q \ne k$. Therefore,
\begin{equation}
\begin{aligned}
    P_1(\mathbf{x}_i)
    &= \frac{e^{\operatorname{sim}(\mathbf{f}_i,\mathbf{A}_k)/\tau}}
    {\sum_{q=1}^K e^{\operatorname{sim}(\mathbf{f}_i,\mathbf{A}_q)/\tau}}\\
    &\geq \frac{1}{1+(K-1)e^{-m_c/(\tau)}}.
\end{aligned}
\end{equation}
As $\tau\to 0^+$, the right-hand side approaches 1. For a poisoned sample,
the corrupted label has strictly lower similarity to $\mathbf{A}_{y_i}$ than
some other center by margin $m_p>0$, giving
\begin{equation}
\begin{aligned}
    P_1(\mathbf{x}_i)
    &\leq \frac{e^{\operatorname{sim}(\mathbf{f}_i,\mathbf{A}_{y_i})/\tau}}
    {e^{\operatorname{sim}(\mathbf{f}_i,\mathbf{A}_{y_i})/\tau}
    +e^{(\operatorname{sim}(\mathbf{f}_i,\mathbf{A}_{y_i})+m_p/2)/\tau}}\\
    &= \frac{1}{1+e^{m_p/(2\tau)}}.
\end{aligned}
\end{equation}
As $\tau\to 0^+$, this approaches 0.

Part (ii). By part (i), as $\tau$ decreases, the gap between clean and poisoned samples in $P_1$ grows without bound. In addition, since $P_2(x_i) = \mathrm{sim}(f_i, A^{\ast}_i)$ is computed directly with the normalized similarity in Eq.~\eqref{eq:cosine_def}, Assumption~\ref{asm:concentration} together with $\|A_k - a^{\star}_k\|_2 \le \Delta$ implies, for any clean sample $x_i$ of class $k$,
\begin{equation}
\begin{aligned}
P_2(x_i) = \max_{q}\mathrm{sim}(f_i,A_q)
&\ge \mathrm{sim}(f_i,A_k)\ge 1-\frac{\delta^2}{4}-\frac{\Delta}{2},
\end{aligned}
\end{equation}
where the last step uses $f_i^{\top}a^{\star}_k \ge 1 - \delta^2/2$ from $\|f_i - a^{\star}_k\|_2 \le \delta$ and $f_i^{\top}A_k \ge f_i^{\top}a^{\star}_k - \|A_k - a^{\star}_k\|_2$. For poisoned samples, $P_2(x_i) \le 1$ holds trivially. Therefore, for clean samples,
\begin{equation}
\begin{aligned}
P(x_i) &\ge \frac{\lambda}{1 + (K-1)e^{-m_c/\tau}} \notag + (1-\lambda)\Bigl(1-\frac{\delta^2}{4}-\frac{\Delta}{2}\Bigr),
\end{aligned}
\end{equation}
For sufficiently small $\tau$, $\delta$, and $\Delta$ satisfying $\lambda > (1-\lambda)\bigl(\frac{\delta^2}{4} + \frac{\Delta}{2}\bigr)$, the clean lower bound strictly exceeds the poisoned upper bound, and hence there exists a threshold $t^{\star} \in (0,1)$ such that $P(x_i) > t^{\star}$ for all clean samples and $P(x_i) \le t^{\star}$ for all poisoned samples.
\end{proof}

\begin{table*}[t]
\centering
\caption{Final classification accuracy (\%) under different label poisoning ratios on Split CIFAR-10, Split CIFAR-100, and ImageNet-R. The best result in each column is highlighted in \textbf{bold}. Results of one representative run are reported; the mean and standard deviation over three independent runs are reported in Table~\ref{tab:poison_ratio_imagenet} and Table~\ref{tab:poison_ratio_cifar10}.}
\label{tab:poison_ratio}
\setlength{\tabcolsep}{4.4pt}
\small
\begin{tabular}{l|ccccc|ccccc|ccccc}
\toprule
\multirow{2}{*}{\textbf{Method}}
& \multicolumn{5}{c|}{\textbf{CIFAR-10}}
& \multicolumn{5}{c|}{\textbf{CIFAR-100}}
& \multicolumn{5}{c}{\textbf{ImageNet-R}} \\
\cmidrule(lr){2-6}
\cmidrule(lr){7-11}
\cmidrule(lr){12-16}
& \textbf{0\%}
& \textbf{10\%}
& \textbf{20\%}
& \textbf{30\%}
& \textbf{40\%}
& \textbf{0\%}
& \textbf{10\%}
& \textbf{20\%}
& \textbf{30\%}
& \textbf{40\%}
& \textbf{0\%}
& \textbf{10\%}
& \textbf{20\%}
& \textbf{30\%}
& \textbf{40\%} \\
\midrule

L2P
& 51.67 & 44.05 & 29.74 & 28.15 & 25.32
& 59.90 & 48.30 & 36.39 & 33.57 & 26.90
& 52.91 & 51.85 & 44.75 & 40.12 & 21.86 \\

DER
& 84.88 & 83.21 & 82.11 & 81.55 & 80.15
& 51.37 & 43.88 & 43.35 & 42.80 & 40.62
& 18.65 & 17.49 & 14.22 & 10.56 & 9.77 \\

DER++
& 85.66 & 83.41 & 78.45 & 75.97 & 72.13
& 52.18 & 46.91 & 37.51 & 34.41 & 30.39
& 15.30 & 14.48 & 12.42 & 10.38 & 10.17 \\

DualPrompt
& 95.05 & 81.20 & 79.30 & 78.70 & 75.78
& 85.75 & 81.30 & 76.83 & 75.94 & 74.40
& 51.71 & 49.52 & 46.94 & 43.98 & 40.63 \\

KeepLoRA
& 94.72 & 79.22 & 65.67 & 57.95 & 49.35
& 80.74 & 55.87 & 39.42 & 29.80 & 19.85
& 82.83 & 60.77 & 36.57 & 26.57 & 16.47 \\

KeepLoRA+CT
& 73.31 & 68.39 & 48.32 & 31.52 & 30.22
& 70.94 & 61.10 & 62.80 & 45.22 & 12.19
& 18.09 & 34.82 & 39.31 & 24.07 & 19.85 \\

CL-LoRA
& 97.15 & 93.48 & 87.73 & 85.27 & 84.55
& 88.32 & 85.50 & 81.39 & 79.50 & 73.13
& 76.83 & 70.32 & 60.11 & 59.17 & 41.89\\

{SR}$^2$-{LoRA}
& \textbf{97.22} & 95.81 & 94.70 & 92.32 & 91.04
& \textbf{91.98} & \textbf{89.03} & 85.05 & 84.97 & 80.74
& \textbf{77.87} & \textbf{74.38} & 68.00 & 64.62 & 56.48 \\

OURS
& 97.08 & \textbf{96.78} & \textbf{96.52} & \textbf{95.46} & \textbf{94.50}
& 87.11 & 86.64 & \textbf{85.82} & \textbf{85.10} & \textbf{84.37}
& 74.39 & 71.35 & \textbf{68.63} & \textbf{65.37} & \textbf{63.49} \\
\bottomrule
\end{tabular}
\end{table*}

\subsection{Theoretical Guarantees for GCSRO}
\label{subsec:theory_gcsro}

\subsubsection{Correctness of Gradient-Coherence Recovery}

\begin{proposition}[Gradient coherence correctly identifies true class membership]
\label{prop:gradient_recovery}
Under Assumptions~\ref{asm:grad_concentration} and~\ref{asm:grad_separation},
if the recovery threshold $h$ is chosen such that
\begin{equation}
    s_{\mathrm{out}}+\xi < h < s_{\mathrm{in}}-\xi,
    \label{eq:threshold_condition}
\end{equation}
then the following hold:
\begin{enumerate}
    \item[(i)] \textbf{Recovery of clean samples:} For any clean sample
    $\mathbf{x}_i$ from class $k$ that was placed into
    $\mathcal{D}^j_{\mathrm{untrusted}}$,
    $S'(\mathbf{x}_i) = \max_k S_k(\mathbf{x}_i) \geq h$,
    so $\mathbf{x}_i$ is admitted to $\mathcal{D}^j_{\mathrm{reliable}}$.
    \item[(ii)] \textbf{Rejection of poisoned samples:} For any sample
    $\mathbf{x}_i$ whose gradient is incoherent with all class prototypes,
    $S'(\mathbf{x}_i) < h$, so $\mathbf{x}_i$ remains in
    $\mathcal{D}^j_{\mathrm{untrusted}}$.
\end{enumerate}
\end{proposition}

\begin{proof}
\textbf{Part (i).} By Assumption~\ref{asm:grad_separation}, for a clean
sample from class $k$,
$\operatorname{sim}(\widehat{\boldsymbol{\phi}}_j^k,\boldsymbol{\phi}_k^\star)
\geq s_{\mathrm{in}}$.
By Assumption~\ref{asm:grad_concentration} and the triangle inequality for
cosine similarity,
\begin{equation}
    \begin{aligned}
    S_k(\mathbf{x}_i)
    &=
    \operatorname{sim}\!\left(\widehat{\boldsymbol{\phi}}_j^k,
    \widetilde{\boldsymbol{\phi}}_j^k\right) \\
    &\geq
    \operatorname{sim}\!\left(\widehat{\boldsymbol{\phi}}_j^k,
    \boldsymbol{\phi}_k^\star\right)-
    \left\|\widetilde{\boldsymbol{\phi}}_j^k
    -\boldsymbol{\phi}_k^\star\right\|_2
    \geq
    s_{\mathrm{in}} - \xi.
    \end{aligned}
\end{equation}
Since $h < s_{\mathrm{in}}-\xi$, we have $S'(\mathbf{x}_i)\ge S_k(\mathbf{x}_i) > h$, and hence
$\mathbf{x}_i$ is admitted to $\mathcal{D}^j_{\mathrm{reliable}}$, which proves (i).

\textbf{Part (ii).} For a poisoned sample whose true class is $q\neq k$ while the
assumed label is $k$, its hypothesis gradient is aligned with the latent
direction of class $q$ rather than with that of class $k$. By
Assumption~\ref{asm:grad_separation}, $\operatorname{sim}(\widehat{\boldsymbol{\phi}}_j^k,\boldsymbol{\phi}_k^\star)\le s_{\mathrm{out}}$, and therefore, by
Assumption~\ref{asm:grad_concentration},
\begin{equation}
    S_k(\mathbf{x}_i)
    \le
    \operatorname{sim}\!\left(\widehat{\boldsymbol{\phi}}_j^k,\boldsymbol{\phi}_k^\star\right)
    +\left\|\widetilde{\boldsymbol{\phi}}_j^k-\boldsymbol{\phi}_k^\star\right\|_2
    \le s_{\mathrm{out}}+\xi
\end{equation}
for every candidate class $k$, so $S'(\mathbf{x}_i)\le s_{\mathrm{out}}+\xi<h$ by
Eq.~\eqref{eq:threshold_condition}. Such samples remain in
$\mathcal{D}^j_{\mathrm{untrusted}}$, which proves (ii).
\end{proof}

\subsection{Effect of Adaptive Reliability Weighting}

The expert objective in Eq.~\eqref{eq:total_compact} weights every recovered sample by the adaptive reliability weight of Eq.~\eqref{eq:alpha_sigmoid}. We restate this weight for the convenience of the analysis:
\begin{equation}
\alpha(x) = \alpha_{\mathrm{base}}\,{\rm clip}\bigl((S'(x)-h)/(1-h+\nu),\,0,\,1\bigr),
\label{eq:adaptive-weight}
\end{equation}
with $\alpha_{\mathrm{base}} > 0$ the base weight, $\nu > 0$ a positive shift that controls how conservatively borderline samples are weighted, and $S'(x) = \max_{k\in\{1,\dots,K\}} S_k(x)$ the maximum gradient-alignment score.

\begin{proposition}[Bounded and monotone influence of recovered samples]
\label{prop:weighting}
For any recovered sample $x$ with $S'(x)\in[h,1]$, the reliability weight in Eq.~\eqref{eq:adaptive-weight} satisfies:
(i) $0 \le \alpha(x) \le \alpha_{\mathrm{base}}(1-h)/(1-h+\nu) < \alpha_{\mathrm{base}}$, i.e., recovered samples never contribute more than trusted samples;
(ii) samples with $S'(x) < h$ receive $\alpha(x)=0$ and are suppressed, while borderline samples with $S'(x) = h+\nu$ receive $\alpha(x) = \alpha_{\mathrm{base}}\nu/(1-h+\nu)$ and are thus down-weighted by the factor $\nu/(1-h+\nu)$;
(iii) $\alpha(x)$ increases monotonically in $S'(x)$ with slope $\alpha_{\mathrm{base}}/(1-h+\nu)$ on $[h,1]$, and this slope decreases as $\nu$ grows, so a larger $\nu$ yields a more conservative weighting of uncertain samples.
\end{proposition}

\begin{proof}
The clip operator restricts its argument to $[0,1]$, which gives the lower bound in (i). For $S'(x)\in[h,1]$ we have $S'(x)-h\le 1-h < 1-h+\nu$, so the argument never reaches one and the upper bound follows from its maximum at $S'(x)=1$. For $S'(x)<h$ the argument is negative and clipping yields $\alpha(x)=0$; for $S'(x)=h+\nu$ the argument equals $\nu/(1-h+\nu)$, giving (ii). On $[h,1]$ the argument is affine and strictly increasing in $S'(x)$ with slope $1/(1-h+\nu)$, which yields (iii) after multiplication by $\alpha_{\mathrm{base}}$.
\end{proof}

\begin{figure*}[t]
    \centering
    \begin{minipage}[c]{0.33\textwidth}
        \centering
        \includegraphics[width=\textwidth, height=5.5cm, keepaspectratio]{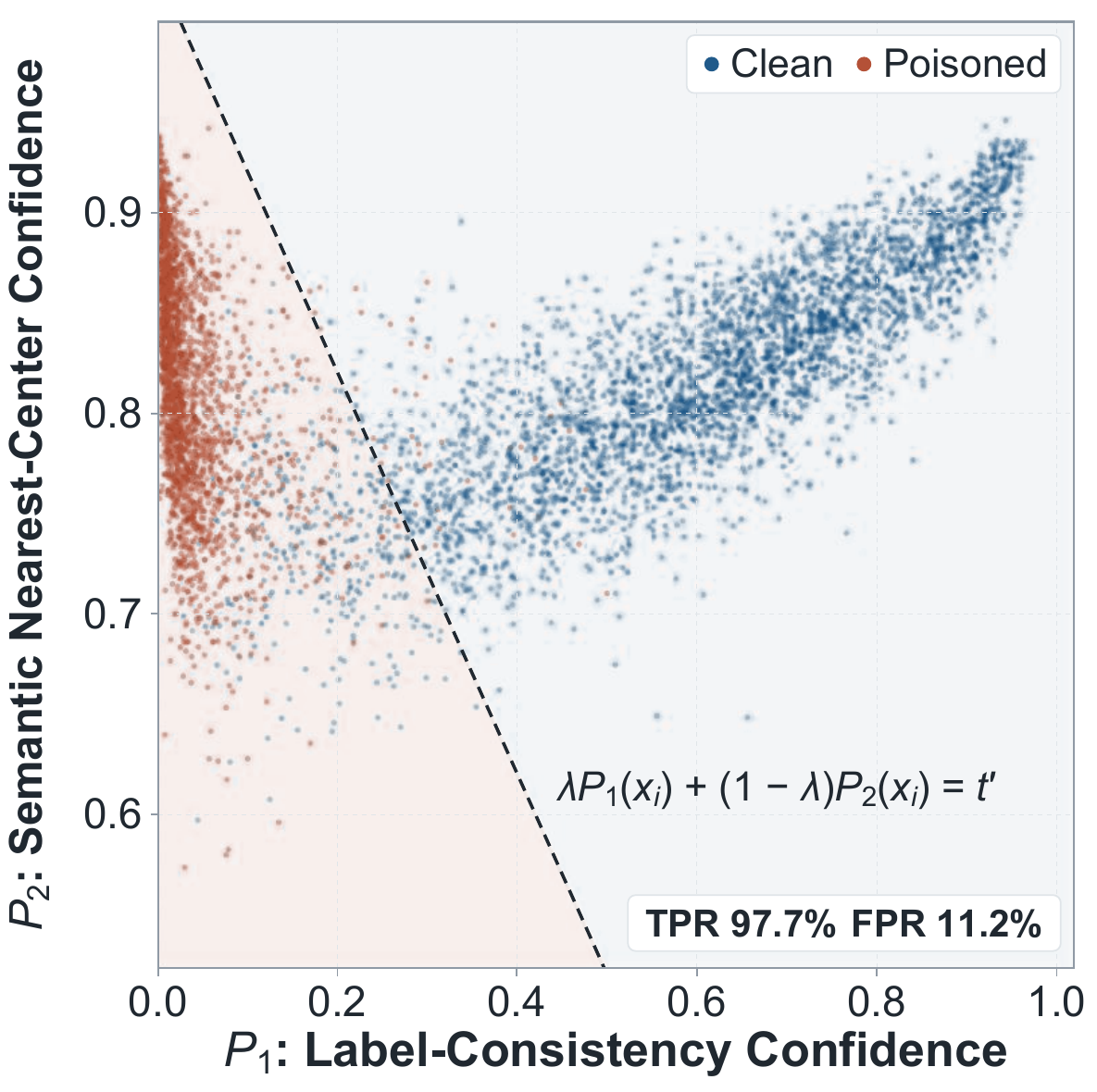}
    \end{minipage}\hfill
    \begin{minipage}[c]{0.33\textwidth}
        \centering
        \includegraphics[width=\textwidth, height=5.5cm, keepaspectratio]{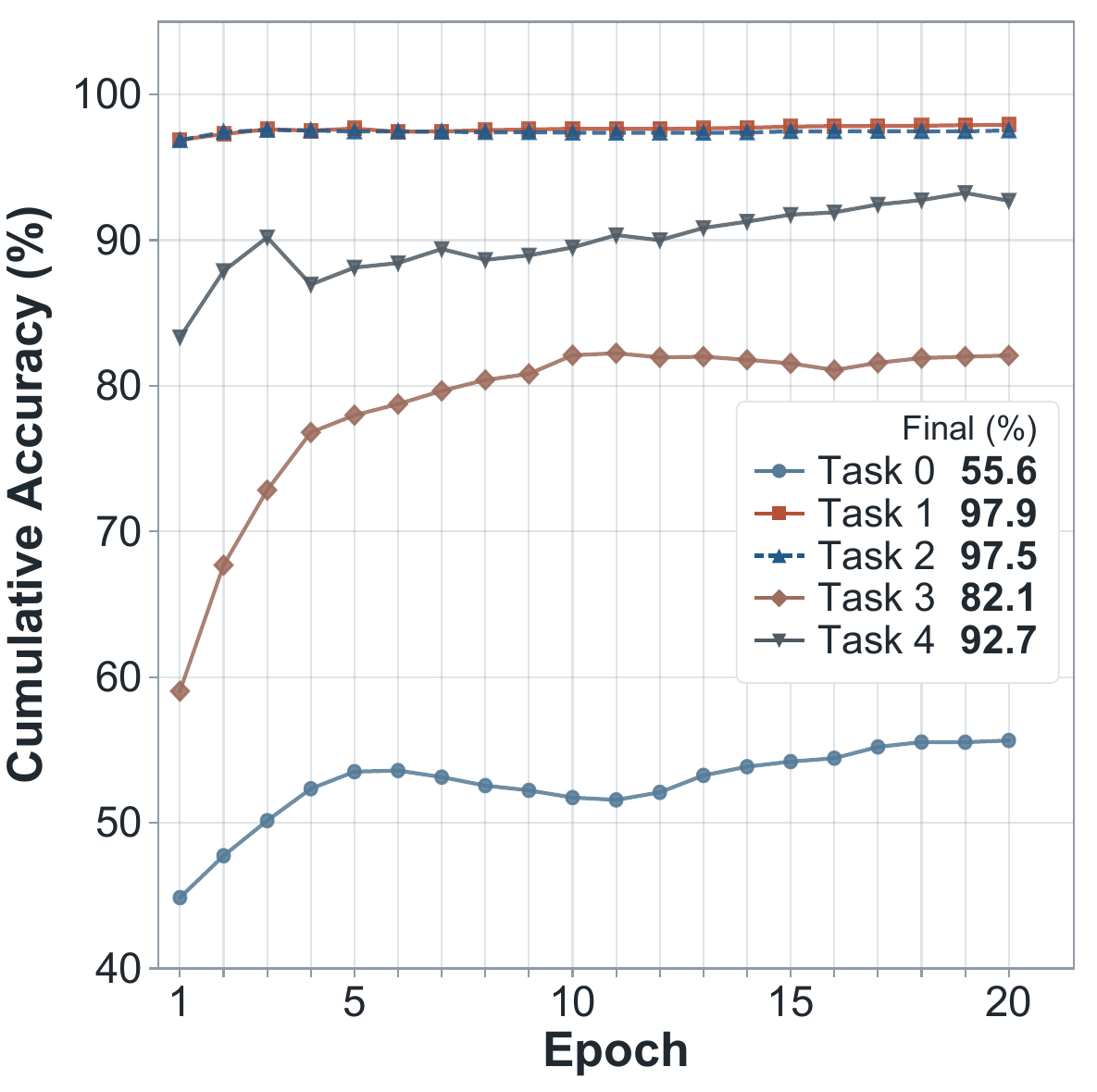}
    \end{minipage}\hfill
    \begin{minipage}[c]{0.33\textwidth}
        \centering
        \includegraphics[width=\textwidth, height=5.5cm, keepaspectratio]{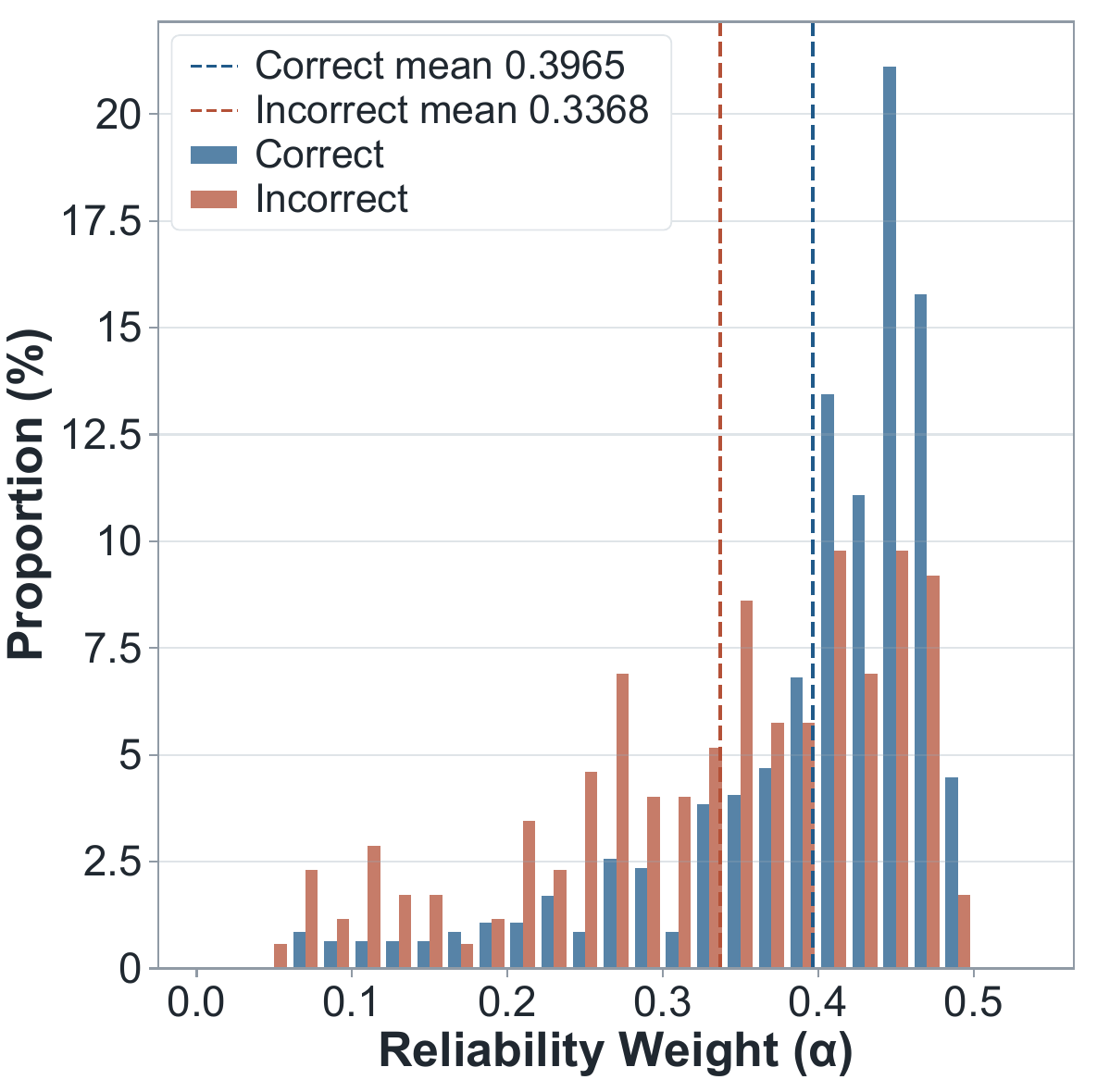}
    \end{minipage}
    
    \vspace{2mm} 
    
    \begin{minipage}[t]{0.33\textwidth}
        \centering
        \small (a) DVPSCE-based Sample Identification
    \end{minipage}\hfill
    \begin{minipage}[t]{0.33\textwidth}
        \centering
        \small (b) GCSRO Recovery Accuracy
    \end{minipage}\hfill
    \begin{minipage}[t]{0.33\textwidth}
        \centering
        \small (c) Reliability Weight Analysis
    \end{minipage}
    \vspace{-6pt}
    \caption{Ablation analysis of the proposed components. (a) Visualization of poisoned and clean samples under the dual-view credibility estimation, where the joint consideration of $P_1$ and $P_2$ enables reliable sample identification.(b) Epoch-wise pseudo-label recovery accuracy of GCSRO across continual learning stages, demonstrating progressive improvement in supervision recovery.(c) Distribution of adaptive reliability weights for correctly and incorrectly recovered samples, showing that reliable corrections receive higher weights.}
\label{fig:comprehensive_analysis}
\vspace{-10pt}
\end{figure*}

\subsection{Overall Robustness Guarantee}

Combining the above results, we obtain the following robustness statement.

\begin{theorem}[Robust learning under bounded poisoning]
Suppose that the spherical concentration, inter-class separation, bounded
poisoning ratio, and gradient separation assumptions hold. If the DVPSCE
confidence threshold $t$ and the GCSRO gradient threshold $h$ are chosen such
that clean samples have confidence and gradient coherence above the thresholds,
while poisoned samples have scores below them, then:
\begin{enumerate}
    \item DVPSCE constructs semantic prototypes whose directions remain close to
    the latent clean class centers;
    \item high-confidence clean samples are retained in
    $\mathcal{D}_{\mathrm{trusted}}^j$;
    \item clean samples mistakenly placed in
    $\mathcal{D}_{\mathrm{untrusted}}^j$ can be recovered by GCSRO if their
    gradients are coherent with a class-wise trusted gradient;
    \item poisoned or outlier samples with incoherent semantic and gradient
    signals are prevented from contributing significantly to model updates.
\end{enumerate}
Consequently, the expected update direction of the expert $E_j$ is biased
toward clean task-specific knowledge rather than poisoning-induced directions.
\end{theorem}

\begin{proof}
By Lemma~\ref{lem:proto_stability} and Propositions~\ref{prop:assignment}--\ref{prop:purity}, spherical clustering with purity filtering
produces prototypes that are stable under bounded feature perturbations and are
dominated by clean semantic components. Proposition~\ref{prop:confidence_separation} shows that the confidence
criterion separates clean and poisoned samples when a semantic margin exists.
Therefore, DVPSCE provides a trusted set with reduced poisoning contamination.

For samples not retained by DVPSCE, Proposition~\ref{prop:gradient_recovery} shows that GCSRO recovers
samples whose gradients are aligned with trusted class-wise update directions
and rejects samples whose gradients are inconsistent with all classes.
Proposition~\ref{prop:weighting} further ensures that even recovered samples contribute according
to their reliability, preventing borderline samples from dominating the update.

Thus, the total training gradient is mainly determined by trusted samples and
highly coherent recovered samples. Since poisoned samples are either filtered
out or assigned small effective weights, their influence on the optimization
trajectory is bounded. Hence, the resulting expert update is aligned with clean
class-discriminative knowledge, completing the proof.
\end{proof}

\section{Experiments}
\label{sec:experiments}

\subsection{Experimental Setup}

\noindent\textbf{Datasets and Attack Protocols.}
We evaluate our method on three class-incremental learning benchmarks: \textbf{Split CIFAR-10}, \textbf{Split CIFAR-100}, and \textbf{ImageNet-R}~\cite{Hendrycks_2021_ICCV}. Split CIFAR-10, Split CIFAR-100, and ImageNet-R are divided into 5, 10, and 20 sequential tasks, containing 2, 10, and 10 classes per task, respectively. Under the CLDP setting, we simulate label replacement attacks by randomly corrupting a proportion of training labels in each task. We consider four poisoning ratios: \textbf{10\%}, \textbf{20\%}, \textbf{30\%}, and \textbf{40\%}. All images are resized to $224\times224$ before feature extraction.


\noindent\textbf{Baselines.}
To evaluate the effectiveness of our framework, we compare it with two categories of competitive methods:
(1) \textit{Standard CL Baselines}: \textbf{L2P}~\cite{Wang2022L2P}, \textbf{DER}~\cite{Yan2021DER}
, \textbf{DER++}~\cite{DarkCL}, and \textbf{DualPrompt}~\cite{Wang2022DualPrompt}, which are representative approaches for mitigating catastrophic forgetting;
(2) \textit{SOTA Competitors}: parameter-efficient and robust learning methods, including \textbf{CL-LoRA}~\cite{CL-LoRA}, \textbf{KeepLoRA}~\cite{KeepLoRA}, and \textbf{SR$^2$-LoRA}~\cite{SR2-LoRA}.
Additionally, we integrate Co-teaching~\cite{han2018coteaching} into \textbf{KeepLoRA}~\cite{KeepLoRA}, denoted as \textbf{KeepLoRA+CT}, as a robust baseline under label poisoning. Following our framework, all methods share the same frozen ViT-B/16 backbone for fair comparison. 





\noindent\textbf{Evaluation Metrics.} The overall performance is quantified using the \textbf{Clean Accuracy (CA)}, defined as the average classification accuracy measured on the clean test sets across all learned tasks after the final task learning is finished.

Under task-ID-free evaluation, the model predicts over all classes seen so far at each stage.
We compute per-task accuracy by grouping the resulting predictions according to the ground-truth task of each test sample.
For each previously learned task, final forgetting is its highest accuracy before the final stage minus its accuracy at the final stage, measured in percentage points.


\noindent\textbf{Framework Configurations.}
\textbf{Pre-trained ViT Backbone.} We employ a unified pre-trained Vision Transformer (\texttt{ViT-Base-Patch16-224}) as the shared backbone network. The backbone parameters are strictly frozen ($\theta_{frozen}$) throughout the continual learning process to retain generalized representations and prevent catastrophic forgetting of pre-trained knowledge.

\noindent \textbf{Task-Specific LoRA Experts.} For each task $T_i$, we embed LoRA branches (${\bf W}_{\rm down} \in \mathbb{R}^{d \times r}, {\bf W}_{\rm up} \in \mathbb{R}^{r \times d}$) into the Query and Value projection layers of deep ViT transformer blocks, whereas shallow blocks adopt cross-task distilled shared LoRA adapters, paired with a cosine-based linear classifier to realize disentangled feature partitioning. To mitigate risks brought by poisoned training data, the frozen pre-trained ViT backbone first extracts spherical semantic prototypes via spherical K-Means clustering. Afterwards, our Dual-View Credibility Filter splits every training batch into trusted and untrusted subsets, and all untrusted samples are further refined through gradient-aligned pseudo-label recovery in the GCSRO pipeline.

\noindent\textbf{Baselines Implementation Details.}
All methods adopt the same ViT-B/16 backbone initialized with 
ImageNet-21K pretrained weights for fair comparison. The 
experiments follow the same class-incremental learning protocol 
and data poisoning settings described in Section~\ref{sec:experiments}.

For replay-based methods, an episodic memory buffer 
$\mathcal{M}$ with a capacity of 500 samples is maintained using 
reservoir sampling. During training, each mini-batch contains 
both current-task samples and replay samples sampled from 
$\mathcal{M}$. DER and DER++ are implemented following their 
original designs, where DER employs logit distillation on replay 
samples, while DER++ further introduces an additional 
classification objective for replayed samples.
For rehearsal-free methods, including L2P and DualPrompt, we 
follow their original prompt-based adaptation strategies without 
using replay buffers. For LoRA-based methods, including 
KeepLoRA, CL-LoRA, and SR$^2$-LoRA, we follow their original 
parameter-efficient adaptation schemes with frozen pretrained 
backbones and task-specific LoRA updates.

\noindent\textbf{Robust Learning Baseline.}
To evaluate the robustness against label poisoning, we further introduce
Co-teaching~\cite{han2018coteaching} as a robust learning baseline.
Specifically, we integrate Co-teaching into KeepLoRA, denoted as
KeepLoRA+CT, which combines the LoRA-based continual learning framework
with small-loss sample selection. Co-teaching maintains two networks
trained in parallel: within each mini-batch, each network selects a fixed
proportion of small-loss samples and feeds them to its peer network for
parameter updates, so that potentially corrupted samples with large
losses are excluded from training. The filtering proportion is controlled
by the forget rate $r$, i.e., each network retains only the $(1-r)$
fraction of samples with the smallest losses. We set $r = 0.5$ for all
datasets and poisoning ratios, meaning that the 50\% highest-loss samples
in each mini-batch are discarded. Note that $r$ is kept fixed rather than
matched to the actual poisoning ratio, since the poisoning severity is
unknown to the defender under our threat model. We also note that the
loss-based ranking becomes increasingly unreliable at higher poisoning
ratios, as poisoned samples are gradually memorized and escape filtering,
while a substantial fraction of discarded samples remain clean.
KeepLoRA+CT is implemented under the same backbone, continual learning
protocol, and poisoning configurations as other baselines, enabling a
fair comparison between conventional robust learning strategies and our
proposed credibility-based sample recovery framework.

\begin{figure*}[t]
    \centering
\includegraphics[width=0.99\textwidth]{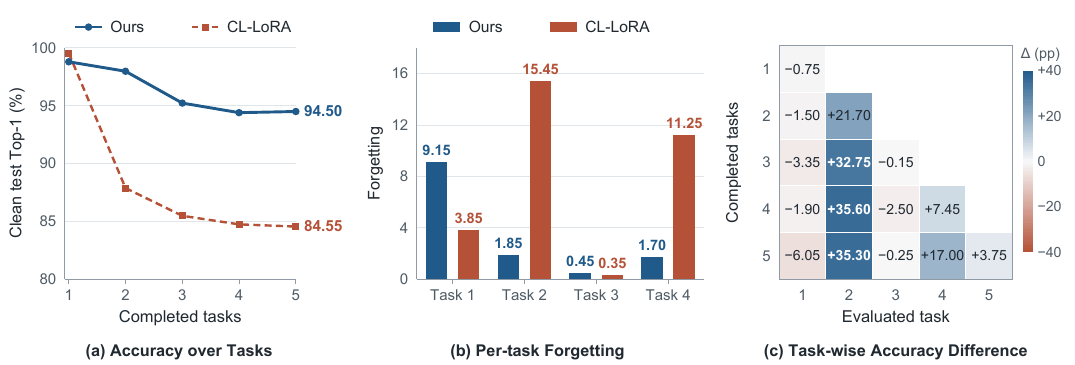}
\vspace{-6pt}
    \caption{Task-wise performance on Split CIFAR-10 under 40\% label poisoning.
    (a) Clean test Top-1 accuracy over all seen classes after each training stage.
    (b) Final forgetting on Tasks~1--4, in percentage points.
    (c) Per-task accuracy difference, computed as the accuracy of our method minus that of CL-LoRA in percentage points.
    Rows denote completed training stages and columns denote evaluated tasks. Blank cells indicate tasks yet to be learned.}
    \label{fig:taskwise_cifar10}
    \vspace{-10pt}
\end{figure*}

\subsection{Main Results}
Table~\ref{tab:poison_ratio} summarizes the clean accuracy under different poisoning ratios. Our method consistently achieves strong performance across benchmarks and exhibits the smallest degradation from clean training to 40\% poisoning in most cases, demonstrating superior robustness to label corruption. Although some baselines perform better at low poisoning ratios, our method remains more stable under severe poisoning. KeepLoRA+CT shows a non-monotonic trend on ImageNet-R because Co-teaching always discards the 50\% highest-loss samples per batch. Under clean data, this removes only clean samples and reduces effective supervision; at moderate poisoning, it filters some poisoned samples; while at high poisoning, the fixed filtering rate cannot eliminate all poisons, leading to degraded performance. This highlights the limitation of static filtering under continual learning with varying poisoning levels.

Although SR$^2$-LoRA achieves higher absolute accuracy under clean conditions, it suffers from a substantially larger performance degradation as the poisoning ratio increases. For instance, on ImageNet-R, SR$^2$-LoRA drops by 21.39\% from 0\% to 40\% poisoning, whereas our method degrades by only 10.90\%. This stability demonstrates that our framework effectively prevents poisoned supervision from being encoded into task-specific parameters, offering a favorable robustness-accuracy trade-off.

\begin{table}[!t]
\centering
\caption{Final classification accuracy (\%) on Split CIFAR-10 at two training-label poisoning ratios. Drop is measured in percentage points (pp).}
\vspace{-6pt}
\label{tab:robust_loss_baselines}
\small
\begin{tabular*}{\columnwidth}{@{\extracolsep{\fill}}lrrr@{}}
\toprule
\textbf{Method} & \textbf{0\%} & \textbf{40\%} & \textbf{Drop (pp)} \\
\midrule
KeepLoRA & 94.72 & 49.35 & 45.37 \\
KeepLoRA+SCE & 92.94 & 33.30 & 59.64 \\
KeepLoRA+APL & 91.35 & 68.82 & 22.53 \\
Ours & \textbf{97.08} & \textbf{94.50} & \textbf{2.58} \\
\bottomrule
\end{tabular*}
\vspace{-6pt}
\end{table}

\noindent\textbf{Comparison with Robust-Loss Baselines.}
We evaluate KeepLoRA variants using symmetric cross entropy (SCE)~\cite{wang2019sce} and active passive loss (APL)~\cite{ma2020apl}.
Table~\ref{tab:robust_loss_baselines} reports final accuracy after five tasks on Split CIFAR-10.
At 40\% training-label poisoning, KeepLoRA+APL improves on KeepLoRA by 19.47 percentage points (68.82\% vs.\ 49.35\%), and KeepLoRA+SCE reaches 33.30\%.
Our method achieves 94.50\% accuracy, 25.68 percentage points above KeepLoRA+APL. Its accuracy drops by 2.58 percentage points from 97.08\% with clean training labels.

\noindent\textbf{Task-wise Analysis under Label Poisoning.}
Fig.~\ref{fig:taskwise_cifar10} compares our method with CL-LoRA on Split CIFAR-10 under 40\% label poisoning using the representative runs in Table~\ref{tab:poison_ratio}.
In Fig.~\ref{fig:taskwise_cifar10}(a), our method leads by 10.10 percentage points after Task~2 and maintains a 9.95-point advantage after the final task, reaching 94.50\% versus 84.55\% for CL-LoRA.
As shown in Fig.~\ref{fig:taskwise_cifar10}(b), average forgetting over Tasks~1--4 decreases from 7.73 to 3.29 percentage points.
The largest reductions occur on Tasks~2 and~4. On Task~1, forgetting increases from 3.85 to 9.15 percentage points.

Fig.~\ref{fig:taskwise_cifar10}(c) shows how the accuracy advantage develops on individual tasks.
On Task~2, our method leads by 21.70 percentage points immediately after learning the task, and the gap grows to 35.30 points by the final stage.
On Task~4, the advantage increases from 7.45 to 17.00 points.
For these two tasks, higher accuracy when each task is first learned and lower subsequent forgetting both contribute to the final advantage under label poisoning.

\begin{table*}[t]
\centering
\caption{Mean and standard deviation of the final classification accuracy (\%) over three independent runs on Split ImageNet-R under different poisoning ratios. The best result in each column is in bold.}
\vspace{-6pt}
\label{tab:poison_ratio_imagenet}
\setlength{\tabcolsep}{22pt}
\footnotesize
\begin{tabular}{lccccc}
\toprule
\textbf{Method}
& \multicolumn{5}{c}{\textbf{Split ImageNet-R}} \\
\cmidrule(lr){2-6}
& \textbf{0\%}
& \textbf{10\%}
& \textbf{20\%}
& \textbf{30\%}
& \textbf{40\%} \\
\midrule

L2P
& \ms{52.80}{0.77} & \ms{51.82}{0.33} & \ms{44.60}{1.18} & \ms{40.00}{0.90} & \ms{21.65}{1.35} \\

DER
& \ms{18.61}{0.38} & \ms{17.46}{0.28} & \ms{14.14}{0.54} & \ms{10.38}{1.15} & \ms{9.52}{0.92} \\

DER++
& \ms{15.28}{0.11} & \ms{14.42}{0.34} & \ms{12.35}{0.71} & \ms{10.26}{1.07} & \ms{9.98}{1.28} \\

DualPrompt
& \ms{51.45}{0.74} & \ms{49.18}{0.55} & \ms{46.60}{1.04} & \ms{43.79}{0.37} & \ms{40.15}{1.70} \\

KeepLoRA
& \ms{82.71}{0.23} & \ms{60.50}{0.40} & \ms{36.22}{0.42} & \ms{26.18}{0.48} & \ms{15.85}{1.43} \\

KeepLoRA+CT
& \ms{17.61}{0.52} & \ms{34.16}{0.79} & \ms{38.75}{2.11} & \ms{23.68}{0.48} & \ms{19.24}{0.80} \\

CL-LoRA
& \ms{76.38}{0.84} & \ms{69.54}{0.96} & \ms{61.31}{1.16} & \ms{58.67}{0.74} & \ms{40.26}{1.57} \\

$\text{SR}^2\text{-LoRA}$
& \textbf{\ms{77.87}{0.24}} & \textbf{\ms{74.12}{0.24}} & \ms{67.46}{0.54} & \ms{64.05}{0.57} & \ms{55.38}{1.14} \\

OURS
& \ms{74.16}{0.38} & \ms{71.14}{0.18} & \textbf{\ms{68.30}{0.36}} & \textbf{\ms{65.05}{0.32}} & \textbf{\ms{63.18}{0.28}} \\

\bottomrule
\end{tabular}
\vspace{-6pt}
\end{table*}

\begin{table*}[t]
\centering
\caption{Mean and standard deviation of the final classification accuracy (\%) over three independent runs on Split CIFAR-10 under different poisoning ratios. The best result in each column is in bold.}
\vspace{-6pt}
\label{tab:poison_ratio_cifar10}
\setlength{\tabcolsep}{23pt}
\footnotesize
\begin{tabular}{lccccc}
\toprule
\textbf{Method}
& \multicolumn{5}{c}{\textbf{Split CIFAR-10}} \\
\cmidrule(lr){2-6}
& \textbf{0\%}
& \textbf{10\%}
& \textbf{20\%}
& \textbf{30\%}
& \textbf{40\%} \\
\midrule

L2P
& \ms{53.70}{2.15} & \ms{43.61}{0.54} & \ms{28.82}{0.83} & \ms{26.84}{1.26} & \ms{22.76}{2.34} \\
DER
& \ms{84.23}{0.60} & \ms{82.88}{0.81} & \ms{82.48}{0.65} & \ms{80.81}{0.66} & \ms{79.46}{0.68} \\
DER++
& \ms{85.29}{0.50} & \ms{83.67}{0.74} & \ms{77.50}{0.85} & \ms{75.37}{1.14} & \ms{71.21}{0.91} \\
DualPrompt
& \ms{94.99}{0.16} & \ms{81.53}{0.68} & \ms{79.32}{0.65} & \ms{77.42}{1.39} & \ms{75.42}{1.21} \\
KeepLoRA
& \ms{94.22}{0.52} & \ms{79.56}{0.78} & \ms{65.51}{0.90} & \ms{56.81}{1.01} & \ms{48.55}{0.77} \\
KeepLoRA+CT
& \ms{73.43}{0.22} & \ms{68.13}{0.56} & \ms{47.54}{0.69} & \ms{32.42}{0.84} & \ms{29.23}{0.91} \\
CL-LoRA
& \ms{97.15}{0.28} & \ms{93.22}{0.62} & \ms{86.69}{0.91} & \ms{84.51}{0.68} & \ms{83.84}{0.65} \\
$\text{SR}^2\text{-LoRA}$
& \textbf{\ms{97.29}{0.22}} & \ms{95.12}{0.65} & \ms{93.71}{0.87} & \ms{91.50}{1.24} & \ms{90.34}{0.77} \\
OURS
& \ms{97.13}{0.63} & \textbf{\ms{96.35}{0.41}} & \textbf{\ms{96.27}{0.35}} & \textbf{\ms{95.42}{0.08}} & \textbf{\ms{94.30}{0.45}} \\

\bottomrule
\end{tabular}
\vspace{-6pt}
\end{table*}

\begin{figure}[!t]
    \centering
\includegraphics[width=0.99\columnwidth]{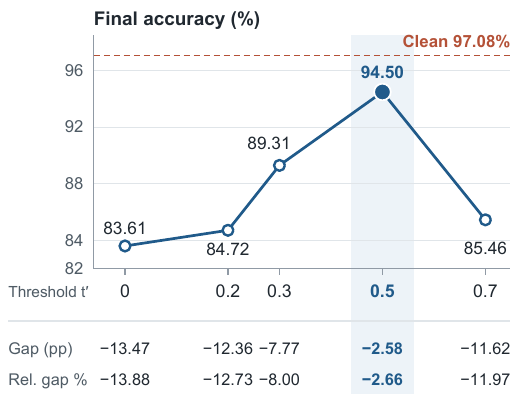}
\vspace{-6pt}
    \caption{Sensitivity to the credibility threshold $t'$ on Split CIFAR-10
    with five tasks and 40\% label-replacement poisoning. Markers show final
    classification accuracy, and the dashed line marks the clean-data accuracy
    (97.08\%). The signed gap is measured in percentage points (pp), and
    the relative gap is expressed as a percentage of the clean-data accuracy.}
    \label{fig:threshold_sensitivity}
    \vspace{-10pt}
\end{figure}

In addition to label replacement attacks, we further evaluate our framework under \textbf{Feature-Space Poisoning}. 

\noindent\textbf{Statistical Analysis.}
To further investigate the robustness of different methods under poisoning attacks, we repeat each experiment with three different random seeds (2026, 2022, and 2003) and report the standard deviations of the final accuracy over these runs in Table~\ref{tab:poison_ratio_imagenet} and Table~\ref{tab:poison_ratio_cifar10}. The random seeds control the data splitting, task ordering, poisoned sample selection, and model initialization. The standard deviation reflects the performance fluctuation of different methods under varying poisoning conditions.

As the poisoning ratio increases, some baseline methods exhibit larger performance fluctuations, indicating that their optimization processes become more sensitive to corrupted supervision. For example, on ImageNet-R, several methods show increased variance under severe poisoning conditions, suggesting that poisoned samples introduce additional uncertainty during continual adaptation. In contrast, our method maintains relatively smaller standard deviations across different poisoning ratios. This indicates that by identifying unreliable samples and reducing the influence of corrupted supervision, our approach can alleviate the performance fluctuation caused by poisoned data and achieve more consistent results across different runs.

\subsection{Additional Results under Feature-Space Poisoning}
\label{subsec:backdoor}

To further evaluate the robustness of our method under feature-space poisoning, we conduct backdoor attack experiments on Split CIFAR-10. Here, feature-space poisoning refers to attacks whose malicious effect manifests as systematic deviations in the feature representations on which our defense operates, which includes trigger-based backdoors whose payloads are realized as feature-space shifts. Specifically, we adopt a patch-based backdoor trigger by inserting a white square into the bottom-right corner of poisoned images. During training, the backdoor is injected into the last four classes (classes~7--10) at a poisoning ratio of 40\%, with class~5 designated as the target class. That is, 40\% of the training samples from the last four classes are embedded with the trigger and relabeled to the target class, while the remaining samples retain their original labels.

During evaluation, we inject the backdoor trigger into 10\%, 20\%, and 40\% of the test samples that do not belong to the target class, forming mixed test sets containing both clean and triggered samples. Since the training-time poisoning configuration is fixed, the Attack Success Rate (ASR), defined as the fraction of triggered samples misclassified as the target class, remains consistent across different test-time injection ratios. We therefore report ASR as a single value for each method. For classification accuracy, we report the results under each of the three test-time injection ratios separately. A lower ASR indicates stronger robustness against the backdoor attack, while a higher accuracy indicates that the model maintains good classification performance.

As shown in Table~\ref{tab:backdoor_cifar10}, the undefended KeepLoRA baseline is almost completely compromised, with the ASR approaching 100\%; meanwhile, its accuracy degrades sharply as the test-time injection ratio grows, indicating that the backdoor both remains activatable and severely corrupts the decision boundary. SR$^2$-LoRA reduces the ASR by a large margin and stabilizes accuracy across injection ratios; however, roughly a quarter of triggered samples are still misclassified into the target class, revealing a residual vulnerability that an adaptive adversary could further exploit. In contrast, our method suppresses the ASR to a low single-digit level---close to the failure rate of an unintended guess on a 10-class problem---while consistently achieving the highest accuracy under every injection ratio. Moreover, our accuracy degrades only mildly as more test samples are triggered, and even under the highest injection ratio it remains comparable to the undefended baseline evaluated under the mildest one. These results indicate that our defense simultaneously neutralizes the backdoor and preserves classification performance, rather than trading one for the other.

\begin{table}[t]
\centering
\caption{Backdoor robustness on Split CIFAR-10. ASR denotes the attack success rate under fixed training-time poisoning. Accuracy is reported at each test-time injection ratio.}
\vspace{-6pt}
\label{tab:backdoor_cifar10}
\setlength{\tabcolsep}{6pt}
\footnotesize
\begin{tabular}{lcccc}
\toprule
\multirow{2}{*}{\textbf{Method}} & \multirow{2}{*}{\textbf{ASR}$\downarrow$} & \multicolumn{3}{c}{\textbf{Acc}$\uparrow$} \\
\cmidrule(lr){3-5}
& & \textbf{10\%} & \textbf{20\%} & \textbf{40\%} \\
\midrule

KeepLoRA & \ms{99.95}{0.07} & \ms{87.08}{0.90} & \ms{79.37}{0.58} & \ms{63.38}{1.12} \\
{SR}$^2$-{LoRA} & \ms{24.91}{0.12} & \ms{88.37}{0.84} & \ms{86.51}{0.43} & \ms{85.82}{0.96} \\
OURS & \ms{5.16}{0.10} & \ms{91.06}{0.31} & \ms{89.22}{0.22} & \ms{88.08}{0.16} \\

\bottomrule
\end{tabular}
\vspace{-6pt}
\end{table}

\subsection{Efficiency and Parameter Analysis}
\label{subsec:efficiency}
Table~\ref{tab:efficiency} compares computational costs on Split CIFAR-10 at 40\% label poisoning. Our method matches CL-LoRA in the reported number of trainable parameters (295K) and inference FLOPs (17.7 G per image). Its peak GPU memory is 14,880 MiB, 118 MiB (0.8\%) above CL-LoRA and 564 MiB below KeepLoRA. Training across five tasks on a single RTX~3090 takes 166--184 min, compared with 125--134 min for CL-LoRA. This range overlaps that of SR$^2$-LoRA (164--178 min), which uses less peak GPU memory. The defense adds training steps for spherical clustering, sample screening, gradient-coherence evaluation, and separate updates on recovered samples. The gradient-coherence evaluation uses gradients with respect to the classifier head $\phi_j$.
\begin{table}[t]
\centering
\caption{Efficiency on Split CIFAR-10 at 40\% label poisoning. Training time covers all five tasks on one NVIDIA RTX 3090. Inference FLOPs are measured per $224\times224$ image.}
\vspace{-6pt}
\setlength{\tabcolsep}{1pt}
\label{tab:efficiency}
\begin{tabular}{lcccc}
\toprule
Method & Trainable Params & FLOPs & Peak GPU Memory & Training Time \\
\midrule
L2P         & 54K   & 18.1 G &  4070MiB &  55-65 min \\           
DualPrompt  & 590K  & 18.2 G &  4309MiB &  80-92 min \\            
KeepLoRA    & 983K  & 18.0 G & 15444 MiB & 90-104 min \\        
CL-LoRA     & 295K  & 17.7 G & 14762 MiB & 125-134 min \\       
SR$^2$-LoRA & 372K  & 17.7 G &  5378MiB & 164-178 min \\           
Ours        & 295K  & 17.7 G & 14880 MiB & 166-184 min \\       
\bottomrule
\end{tabular}
\vspace{-6pt}
\end{table}

\subsection{Ablation Studies}
\label{subsec:ablation_studies}

We evaluate the contribution of each component on Split CIFAR-10.
Three variants are compared:
(i) \emph{No Defense}, which trains the LoRA expert directly on the poisoned stream;
(ii) \emph{+ DVPSCE}, which filters suspicious samples via the dual-view credibility estimation but discards them without further exploitation;
(iii) \emph{+ GCSRO (Full)}, which additionally recovers reliable supervision from the untrusted subset via gradient-coherent pseudo-labeling.

All three variants use the same backbone and task-decayed distillation schedule (Section~\ref{subsec:cl_framework}). At 40\% poisoning, the schedule accounts for the 0.98-point gap between \emph{No Defense} in the ablation and CL-LoRA in Table~\ref{tab:poison_ratio}.

Because the clean accuracy on Split CIFAR-10 is near-saturated (97.08\%), absolute accuracy differences between defense variants are small. We therefore report two relative indicators: \emph{retention rate} at 40\% poisoning, $\mathrm{Ret}_{40\%} = \mathrm{Acc}_{40\%}/\mathrm{Acc}_{0\%}$, and \emph{gap-closure ratio}, $\mathrm{GC}_{40\%} = (\mathrm{Acc}_{40\%} - \mathrm{Acc}_{40\%}^{\mathrm{ND}})/(\mathrm{Acc}_{0\%}^{\mathrm{ND}} - \mathrm{Acc}_{40\%}^{\mathrm{ND}})$, where superscript ND refers to the No Defense baseline. Ret measures the fraction of clean accuracy retained, and GC measures how much of the degradation caused by 40\% poisoning is recovered.

As shown in Table~\ref{tab:ablation_c10}, No Defense degrades substantially as the poisoning ratio increases, dropping from 96.89\% on clean data to 83.57\% at 40\% poisoning ($-$13.32 points). Adding DVPSCE recovers over half of this degradation, reaching 90.78\% at 40\% poisoning with a retention rate of 93.53\% and a gap-closure ratio of 54.13\%, which confirms that credibility-based filtering alone removes most poisoned supervision. Further incorporating GCSRO consistently improves accuracy across all ratios, attaining 94.50\% at 40\% poisoning---only 2.58 points below its own clean accuracy---with a retention rate of 97.34\% and a gap-closure ratio of 82.06\%. Notably, under mild poisoning (10\%) the full framework almost matches the clean performance (96.78\% vs.\ 97.08\%). These results demonstrate the complementary effects of the two components: DVPSCE supplies a reliable trusted subset, while GCSRO converts the remaining suspicious samples into useful, gradient-consistent supervision instead of discarding them.

\begin{table*}[t]
\centering
\caption{Component-wise ablation on Split CIFAR-10 under different label-poisoning ratios. Accuracy (\%) is reported at each poisoning ratio. Ret$_{40\%}$ and GC$_{40\%}$ denote the retention rate and gap-closure ratio at 40\% poisoning.}
\vspace{-6pt}
\label{tab:ablation_c10}
\setlength{\tabcolsep}{18pt}
\small
\begin{tabular}{cccccc|cc}
\hline
\multirow{2}{*}{Variant} & \multicolumn{5}{c|}{Accuracy (\%) at poisoning ratio} & \multirow{2}{*}{Ret$_{40\%}$} & \multirow{2}{*}{GC$_{40\%}$} \\
\cline{2-6}
 & 0\% & 10\% & 20\% & 30\% & 40\% & & \\
\hline
No Defense     & 96.89 & 93.37 & 87.02 & 85.15 & 83.57 & 86.25 & 0.00 \\
+ DVPSCE       & 97.06 & 94.12 & 92.39 & 91.43 & 90.78 & 93.53 & 54.13 \\
+ GCSRO (Full) & 97.08 & 96.78 & 96.52 & 95.46 & 94.50 & 97.34 & 82.06 \\
\hline
\end{tabular}
\vspace{-6pt}
\end{table*}

\noindent\textbf{Effectiveness of the Poisoned Sample Identification.}
To evaluate the effectiveness of DVPSCE, we test 10,000 CIFAR-10 samples from two classes under a 40\% poisoning ratio. DVPSCE achieves a \textbf{97.7\%} detection rate with only \textbf{2.3\%} false negatives and \textbf{11.2\%} false positives, demonstrating reliable poisoned sample identification while preserving most clean samples. The low false negative rate further ensures a robust foundation for subsequent supervision recovery and prototype refinement.

Label-consistency confidence $P_1$ serves as the primary filter by checking whether the assigned label agrees with the sample's features. Nearest-prototype confidence $P_2$ complements this check by assessing whether the sample matches any class prototype. As shown in Table~\ref{tab:credibility_view_ablation}, $P_1$ and $P_2$ alone yield final accuracies of 91.47\% and 86.91\%, respectively, while their combination achieves the highest accuracy of 94.50\%.

\begin{table}[!t]
\centering
\caption{Final accuracy for different credibility scores on Split CIFAR-10 with 40\% label poisoning.}
\vspace{-6pt}
\label{tab:credibility_view_ablation}
\small
\begin{tabular*}{\columnwidth}{@{\extracolsep{\fill}}lr@{}}
\toprule
\textbf{Credibility score} & \textbf{Final accuracy (\%)} \\
\midrule
Label-consistency confidence ($P_1$ only) & 91.47 \\
Nearest-prototype confidence ($P_2$ only) & 86.91 \\
Joint confidence ($P_1$ and $P_2$) & 94.50 \\
\bottomrule
\end{tabular*}
\vspace{-6pt}
\end{table}

\noindent\textbf{Effectiveness of GCSRO.}
To evaluate the reliability of GCSRO, we track prototype-based pseudo-label recovery over 20 training epochs across continual learning stages. Fig.~\ref{fig:comprehensive_analysis} reports the \textit{Recovery Accuracy} and epoch-wise \textit{Standard Deviation (Std.)}, measuring recovery correctness and stability, respectively. Higher accuracy with lower Std. indicates more reliable supervision recovery.

Task~0 achieves only 55.60\% recovery accuracy with a relatively large Std. ($\pm$6.27\%) due to the immature prototype space. Afterwards, GCSRO consistently maintains over 80\% accuracy with lower variance, indicating that evolving prototypes provide reliable semantic guidance. Although Task~3 shows a slight drop because stricter filtering removes more unreliable poisoning samples, this improves recovery robustness by suppressing erroneous supervision. Overall, GCSRO progressively enhances supervision recovery as the prototype space becomes more structured.

\noindent\textbf{Analysis of the Adaptive Reliability Weighting.}
To verify adaptive reliability weighting, we compare the weight distributions of correctly and incorrectly recovered samples. As shown in Fig.~\ref{fig:comprehensive_analysis}, correctly recovered samples obtain higher average weights (0.3965 vs. 0.3368), indicating that the proposed weighting mechanism effectively emphasizes reliable corrections while suppressing potential errors despite some overlap.

\noindent\textbf{Sensitivity to the Credibility Threshold.}
We vary the DVPSCE credibility threshold $t'$, which determines whether a training sample enters the trusted or untrusted subset. As shown in Fig.~\ref{fig:threshold_sensitivity}, final accuracy increases from 83.61\% at $t'=0$ to 94.50\% at $t'=0.5$, the best result among the five tested thresholds. At $t'=0.5$, the gap to the 97.08\% clean-data accuracy is 2.58 percentage points (2.66\% relative). Increasing the threshold to $t'=0.7$ reduces accuracy to 85.46\%. This pattern is consistent with a trade-off between admitting mislabeled samples at low thresholds and excluding useful clean samples at high thresholds.

\section{Conclusion}

We presented a framework for continual learning under data poisoning that couples prototype-based screening with selective recovery. DVPSCE combines label consistency and nearest-prototype confidence in a frozen feature space to identify trusted samples. GCSRO evaluates gradient agreement with class-specific references estimated from those samples. Samples that pass this check receive prototype-based pseudo-labels and contribute to a separate update with adaptive reliability weights.

On Split CIFAR-10 with 40\% label poisoning, DVPSCE raises final accuracy from 83.57\% without a defense to 90.78\%, and adding GCSRO raises it to 94.50\%. The credibility ablation confirms that the two cues work best together. At the same poisoning ratio, the method also attains the highest final accuracy among the evaluated methods on Split CIFAR-100 and ImageNet-R in representative runs. In the separate backdoor evaluation on Split CIFAR-10, the attack success rate is 5.16\%.

The task-wise comparison with CL-LoRA on Split CIFAR-10 further shows how the final accuracy gains develop. At 40\% label poisoning, mean forgetting over the earlier tasks decreases from 7.73 to 3.29 percentage points. On Tasks~2 and~4, both higher initial accuracy and lower subsequent forgetting contribute to the final advantage. Forgetting increases on Task~1, showing that the benefit varies across the task sequence.

The theoretical analysis identifies conditions under which credibility scores separate clean and poisoned samples and class-specific gradient alignment recovers clean examples from the untrusted subset. Adaptive reliability weights limit the contribution of borderline recoveries. This design makes additional supervision available for continual adaptation using only current-task data.

Recovery depends on representative trusted examples. The threshold study illustrates the trade-off between limiting corrupted supervision and retaining useful training examples. Future work could adapt credibility thresholds to changing task distributions and evaluate recovery under class- and instance-dependent label noise.

\bibliographystyle{IEEEtran}
\bibliography{tpami}

\vspace{-40pt}
\begin{IEEEbiography}
[{\includegraphics[width=1in,height=1.25in,clip,keepaspectratio]{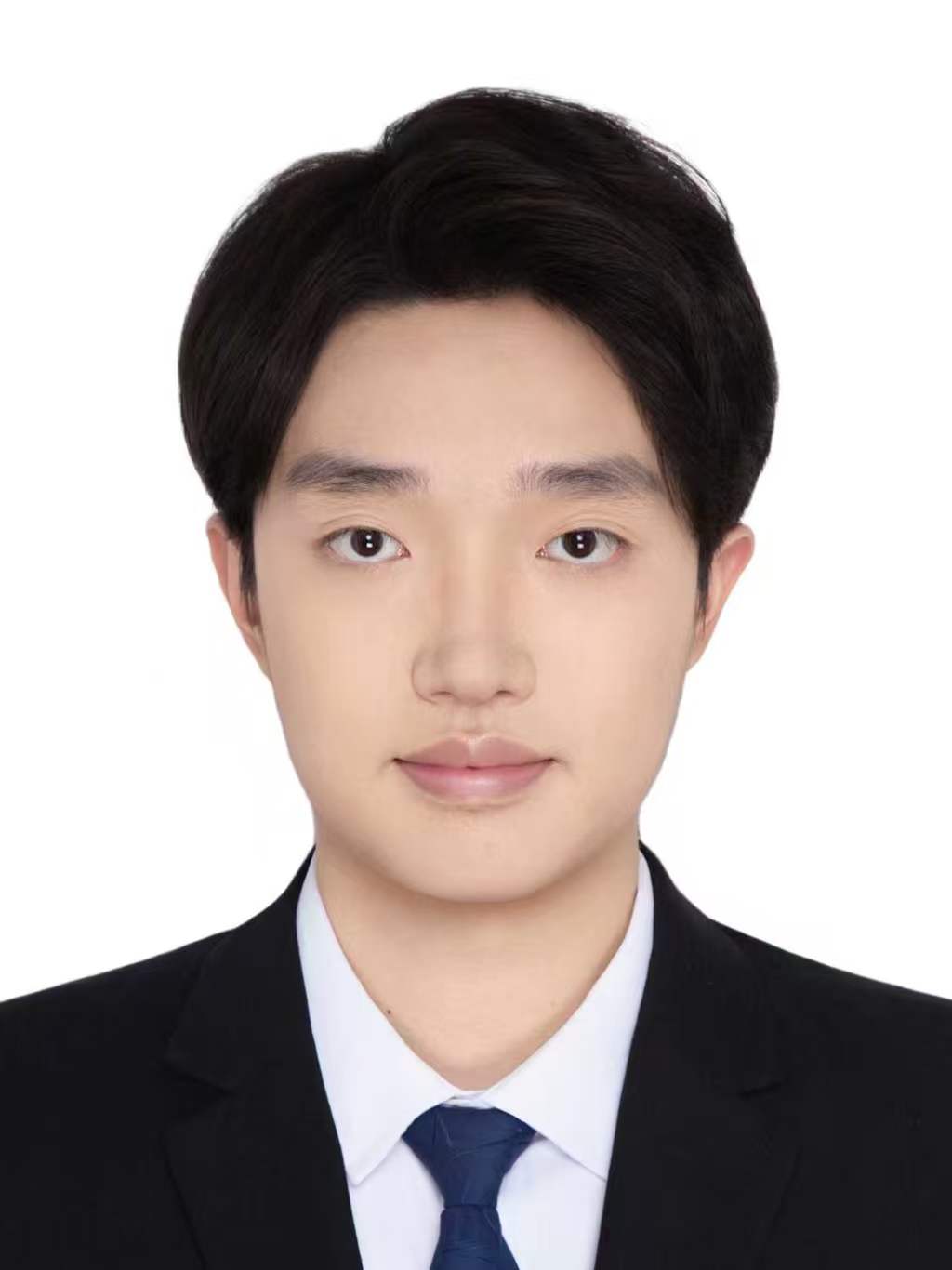}}]{Zijie Zhou} is currently pursuing the master degree at University of Electronic Science and Technology of China (UESTC). He received the bachelor degree from Electronic Science and Technology of China (UESTC), in 2026. His research interests include continual learning and deep learning.
\end{IEEEbiography}

\begin{IEEEbiography}
[{\includegraphics[width=1in,height=1.25in,clip,keepaspectratio]{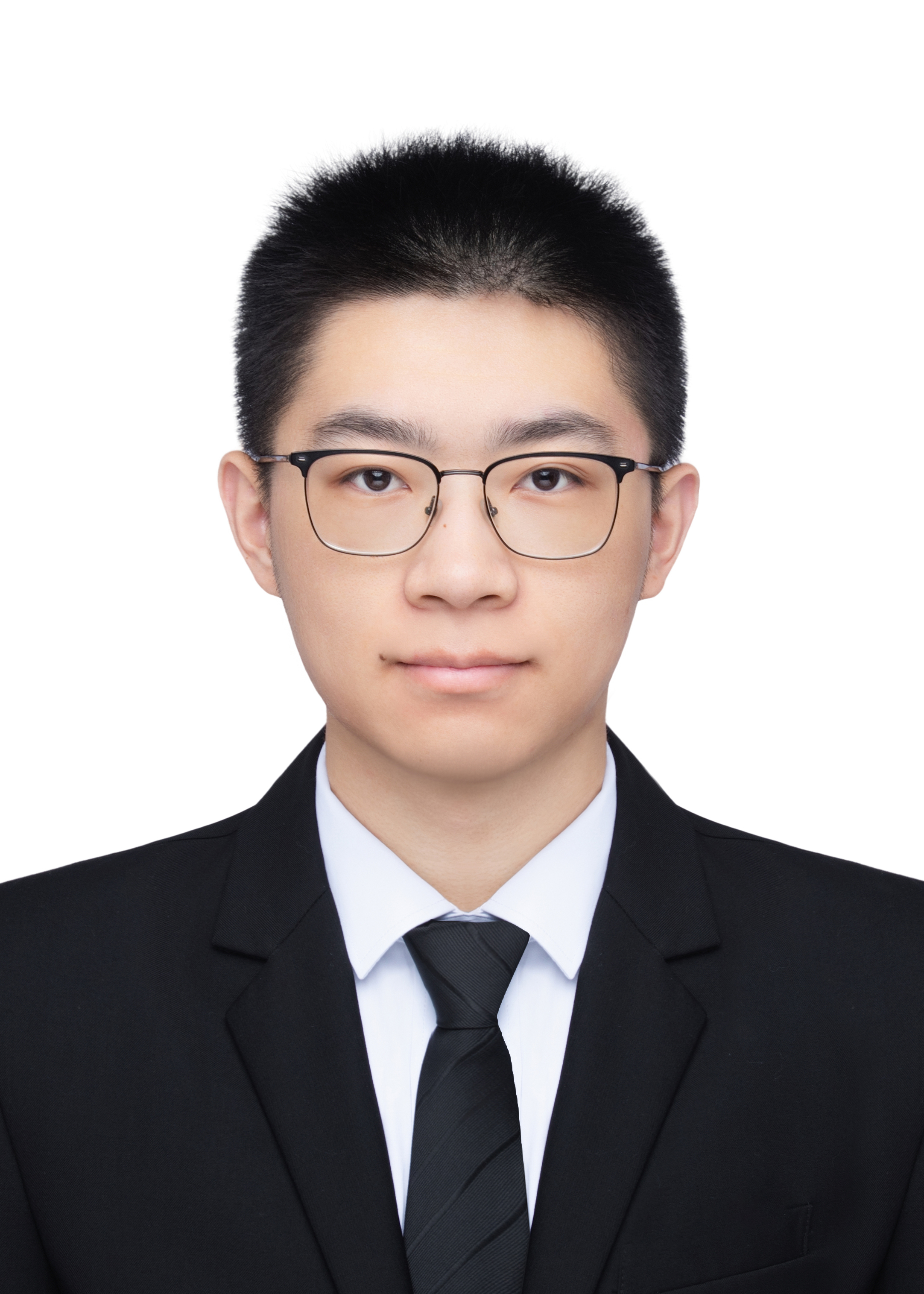}}]{Wanxing Zhu} is currently pursuing the Ph.D. degree at the University of Electronic Science and Technology of China (UESTC). His research interests include model security in continual learning scenarios.
\end{IEEEbiography}

\begin{IEEEbiography}
[{\includegraphics[width=1in,height=1.25in,clip,keepaspectratio]{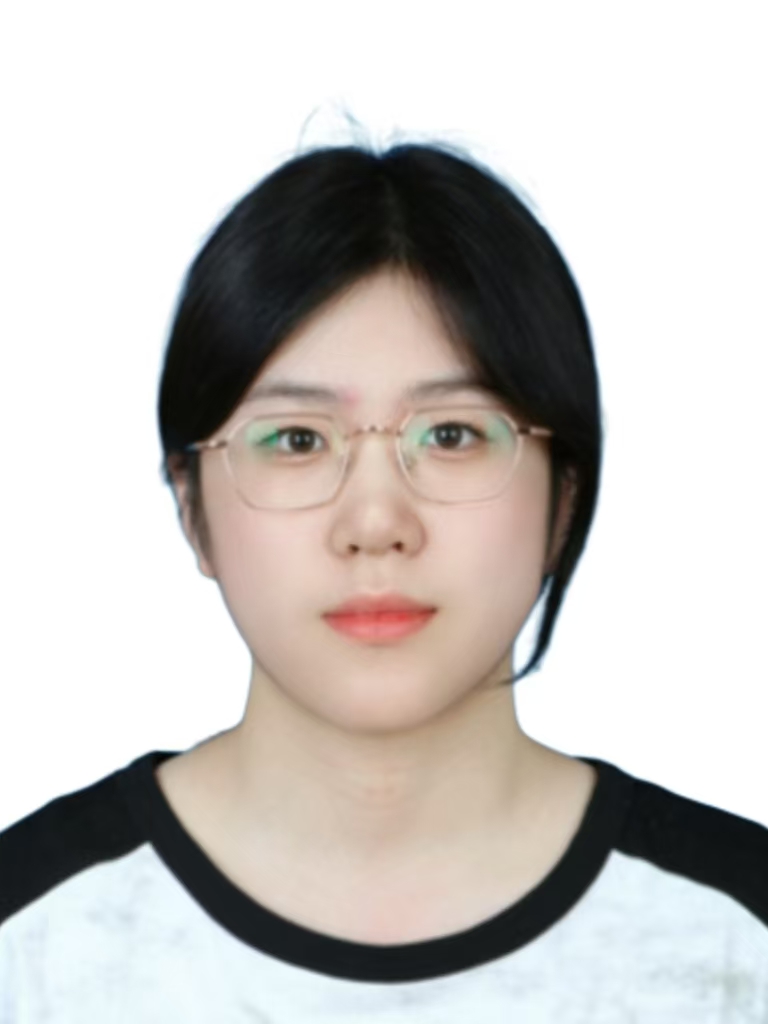}}]{Wangshu Ma} is currently pursuing a bachelor's degree in software engineering at the University of Electronic Science and Technology of China (UESTC), Chengdu, China.
\end{IEEEbiography}

\begin{IEEEbiography}
[{\includegraphics[width=1in,height=1.25in,clip,keepaspectratio]{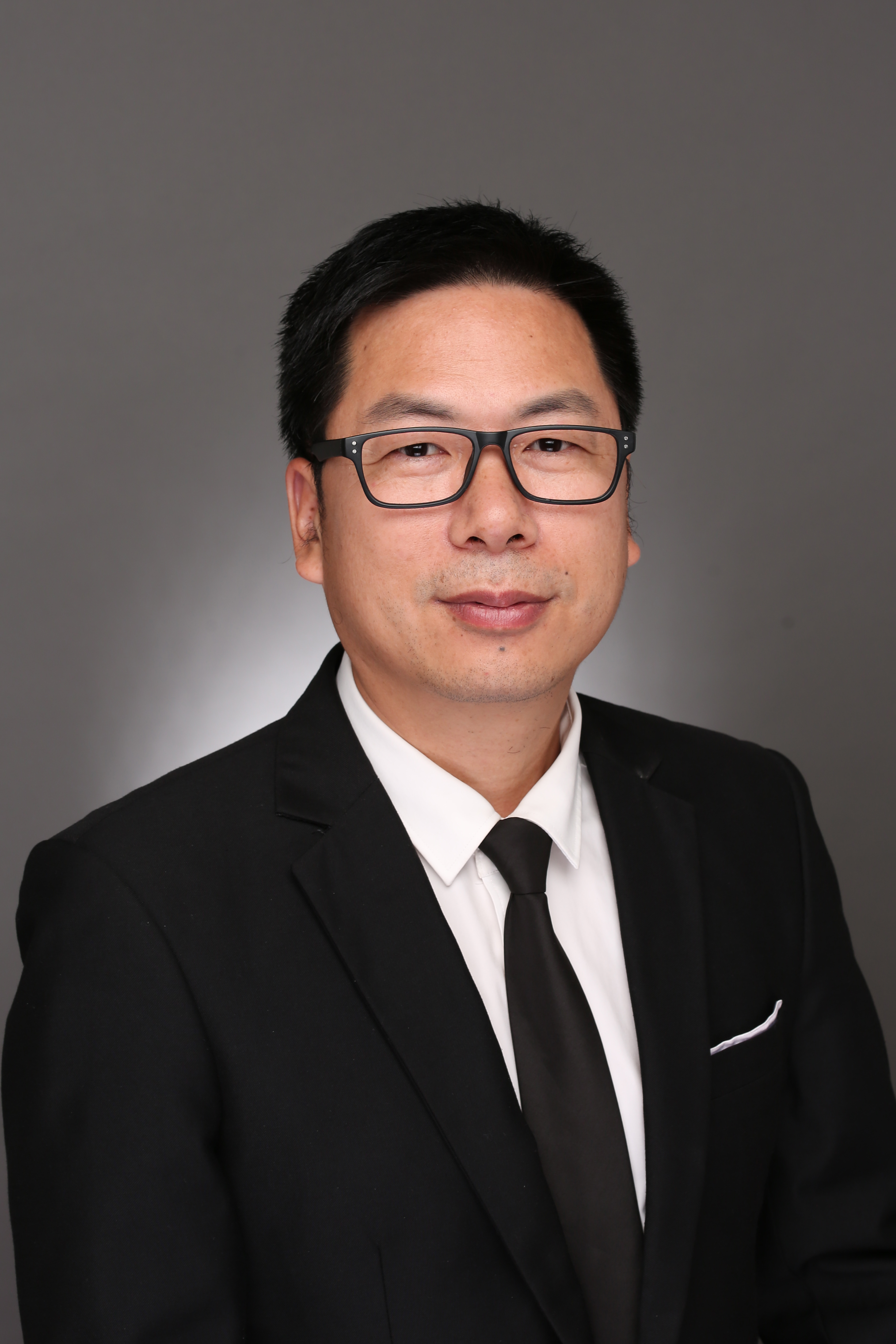}}]{Qihe Liu} received the B.S. degree in mathematics from Sichuan Normal University, Chengdu, China, in 1995, the M.S. degree in mathematics from Sichuan University, Chengdu, China, in 1998, and the Ph.D. degree in computer application technology from the University of Electronic Science and Technology of China (UESTC), Chengdu, China, in 2005. Since 1998, he has been with the School of Computer Science and Engineering, UESTC, where he is currently an Associate Professor. 
\end{IEEEbiography}

\begin{IEEEbiography}
[{\includegraphics[width=1in,height=1.25in,clip,keepaspectratio]{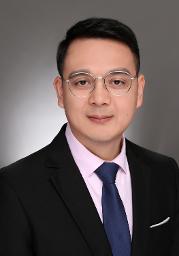}}]{Shijie Zhou} (Member, IEEE) received the Ph.D. degree in computer application technology from the University of Electronic Science and Technology of China (UESTC), Chengdu, China, in June 2004, where he has since been with the School of Computer Science and Engineering. He was a Visiting Scholar at the University of Hong Kong from September 2006 to April 2007 and at Purdue University from January 2009 to January 2010. 
\end{IEEEbiography}

\begin{IEEEbiography}
[{\includegraphics[width=1in,height=1.25in,clip,keepaspectratio]{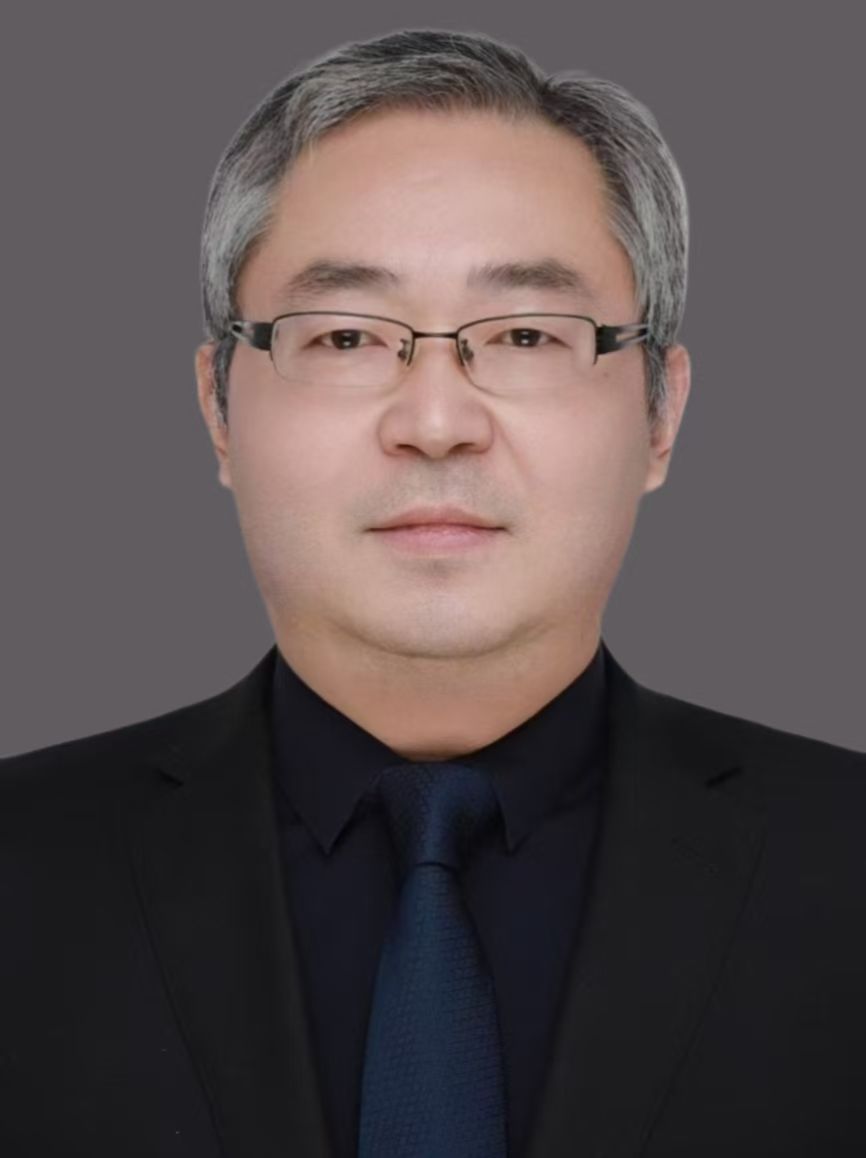}}]{Jiguo Yu} (Fellow, IEEE) received the B.S. and M.S. degrees from Qufu Normal University, Qufu, China, and the Ph.D. degree from Shandong University, Jinan, China. He is currently a Professor with the School of Information and Software Engineering, University of Electronic Science and Technology of China (UESTC), Chengdu, China. He was previously a Professor and Dean with the School of Computer Science and Technology, Qilu University of Technology, Jinan, China, and a Professor with Qufu Normal University. 
\end{IEEEbiography}

\begin{IEEEbiography}
[{\includegraphics[width=1in,height=1.25in,clip,keepaspectratio]{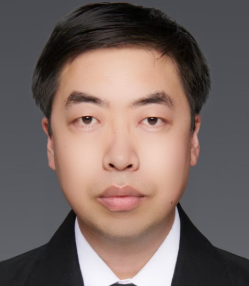}}]{Fei Ye} is currently a full professor at University of Electronic Science and Technology of China (UESTC). He got the PhD degree from University of York. He received the bachelor degree from Chengdu University of Technology, China, in 2014 and the master degree in computer science and technology from Southwest Jiaotong University, China, in 2018. His research topics includes deep generative image models, lifelong learning and mixture models.
\end{IEEEbiography}

\vfill
\end{document}